\documentclass[11pt,a4paper]{article}
\usepackage[T1]{fontenc}
\usepackage{lmodern}
\usepackage{amsmath,amssymb,bm}
\usepackage{mathpazo}
\usepackage[scaled=0.91]{helvet}
\usepackage[margin=1in,headheight=23pt,
  headsep=13pt,footskip=25pt]{geometry}
\usepackage{microtype}
\usepackage{array,graphicx,adjustbox,booktabs,makecell}
\usepackage{caption,placeins}
\usepackage{titlesec,fancyhdr,enumitem}
\usepackage{xcolor}
\usepackage{cite}
\usepackage{xurl}
\usepackage{needspace}
\usepackage{hyperref}

\definecolor{ink}{HTML}{162C3C}
\definecolor{accent}{HTML}{126173}
\definecolor{muted}{HTML}{465966}
\definecolor{hairline}{HTML}{B6C7CB}
\hypersetup{
  pdftitle={Non-Player Track Removal Using Group-Level Spatial and Motion Features for Multi-Object Tracking in Sports Videos},
  pdfauthor={Shota Shinjo, Akinori Hidaka},
  pdfsubject={Multi-object tracking in sports videos},
  pdfkeywords={multi-object tracking, sports analytics, non-player track removal, TrackID3x3, TeamTrack},
  colorlinks=true,linkcolor=accent,citecolor=accent,urlcolor=accent,
  bookmarksnumbered=true,bookmarksopen=false,pdfdisplaydoctitle=true}
\renewcommand{\headrule}{\vspace{-3pt}\hbox to\headwidth{\color{hairline}\leaders\hrule height 0.5pt\hfill}}
\fancypagestyle{firstpage}{\fancyhead{}\renewcommand{\headrule}{}}

\titleformat{\section}{\sffamily\Large\bfseries\color{ink}}{\textcolor{accent}{\thesection}}{0.65em}{}
\titleformat{\subsection}{\sffamily\large\bfseries\color{ink}}{\thesubsection}{0.65em}{}
\titleformat{\subsubsection}{\sffamily\normalsize\bfseries\color{accent}}{\thesubsubsection}{0.65em}{}
\titleformat{\paragraph}[block]{\normalsize\bfseries}{\theparagraph}{0.6em}{}
\titleformat{\subparagraph}[block]{\normalsize\itshape}{\thesubparagraph}{0.6em}{}
\titlespacing*{\section}{0pt}{15pt plus 3pt minus 2pt}{7pt}
\titlespacing*{\subsection}{0pt}{12pt plus 3pt minus 2pt}{5pt}
\titlespacing*{\subsubsection}{0pt}{10pt plus 2pt minus 2pt}{4pt}
\titlespacing*{\paragraph}{0pt}{8pt plus 2pt minus 1pt}{3pt}
\titlespacing*{\subparagraph}{0pt}{7pt plus 2pt minus 1pt}{3pt}
\AddToHook{cmd/section/before}{\Needspace{5\baselineskip}}
\AddToHook{cmd/subsection/before}{\Needspace{4.5\baselineskip}}
\AddToHook{cmd/subsubsection/before}{\Needspace{4\baselineskip}}
\setlist[itemize]{leftmargin=1.6em,topsep=5pt,itemsep=4pt,parsep=0pt,
  label=\textcolor{accent}{\textbullet}}
\renewcommand{\thesection}{\Roman{section}}
\renewcommand{\thesubsection}{\thesection-\Alph{subsection}}
\renewcommand{\thesubsubsection}{\thesubsection\arabic{subsubsection}}

\makeatletter
\newcommand{\tfootnote}[1]{\gdef\fundingnote{#1}}
\newcommand{\appendices}{\appendix
  \renewcommand{\thesection}{\Alph{section}}%
  \titleformat{\section}{\sffamily\Large\bfseries\color{ink}}{\textcolor{accent}{Appendix \thesection}}{0.65em}{}}
\newcommand{\bstctlcite}[1]{\@bsphack
  \if@filesw\immediate\write\@auxout{\string\citation{#1}}\fi\@esphack}
\makeatother
\newenvironment{keywords}{\par\smallskip\noindent\small
  \textsf{\textbf{\color{accent}Keywords}}\enspace\ignorespaces}{\par\medskip}

\title{Non-Player Track Removal Using Group-Level Spatial and Motion Features for Multi-Object Tracking in Sports Videos}
\tfootnote{This work was partially supported by Research Institute for Science and Technology of Tokyo Denki University Grant Number Q25J-01/Japan.}

\author{Shota Shinjo\textsuperscript{1}\qquad Akinori Hidaka\textsuperscript{1,2}}
\date{}
\makeatletter
\renewcommand{\maketitle}{%
  \thispagestyle{firstpage}
  \begingroup
  \setlength{\parindent}{0pt}\setlength{\parskip}{0pt}
  \raggedright
  {\sffamily\bfseries\small\color{accent}\textls[110]{PREPRINT}\hspace{1em}%
    \leaders\hrule height 0.65pt\hfill\kern0pt\par}
  \vspace{13pt}
  {\fontsize{23}{26}\selectfont\bfseries\color{ink}\@title\par}
  \vspace{10pt}
  {\large\@author\par}
  \vspace{5pt}
  {\sffamily\small\color{muted}
    \textsuperscript{1}Graduate School of Science and Engineering, Tokyo Denki University, Saitama 350-0394, Japan\par
    \textsuperscript{2}School of Science and Engineering, Tokyo Denki University, Saitama 350-0394, Japan\par
    \vspace{3pt}
    Corresponding author\enspace Shota Shinjo\enspace
    \href{mailto:25rmu07@ms.dendai.ac.jp}{25rmu07@ms.dendai.ac.jp}\par}
  \endgroup}
\makeatother

\renewenvironment{abstract}{%
  \par\addvspace{12pt}
  \noindent{\large\sffamily\bfseries\color{accent}\abstractname}\par\nobreak
  \vspace{2pt}\small\linespread{1.045}\selectfont\noindent\ignorespaces}{\par}
\begin{document}
\bstctlcite{IEEEcontrol}
\maketitle
\begin{abstract}
Player tracking is important for analyzing individual movements and team behavior in sports.
However, tracking-by-detection systems may also track referees, spectators, and other non-players.
Fine-tuning a detector for one recording environment can reduce these false positives, but domain shift may degrade performance in others.
Some track filters rely on manually delineated playing areas and hand-crafted rules, complicating deployment in new settings.
We propose a learning-based post-processing method that exploits individual track behavior and collective motion patterns characteristic of team sports to identify and remove non-player tracks.
The Track Observation Ratio measures how often a track appears, while the In-Area Observation Ratio measures the fraction of its observations within the player activity area.
We infer this area from the tracks' spatial distribution without manual annotation. To distinguish players from others sharing this area, our Relative Motion Histogram (RM-Hist) captures each individual's movement direction and magnitude relative to the group.
Using these features, an XGBoost classifier learns which tracks to retain, replacing hand-crafted exclusion rules.
The method requires no modifications to existing detectors or trackers.
We evaluated the method on TeamTrack and TrackID3x3 basketball videos under four recording conditions. Using the two ratios increased mean Higher Order Tracking Accuracy (HOTA) from 44.41 for unfiltered tracking to 54.87.
This configuration improved HOTA in all four cross-condition transfers without retraining the classifier on target data, raising the mean from 45.73 to 55.64.
In both TrackID3x3 transfer directions, adding RM-Hist increased mean HOTA and reduced its standard deviation across four source-side training and validation splits.
\end{abstract}



\section{Introduction}

\begin{figure*}[!t]
\centering
\includegraphics[width=\textwidth,keepaspectratio]{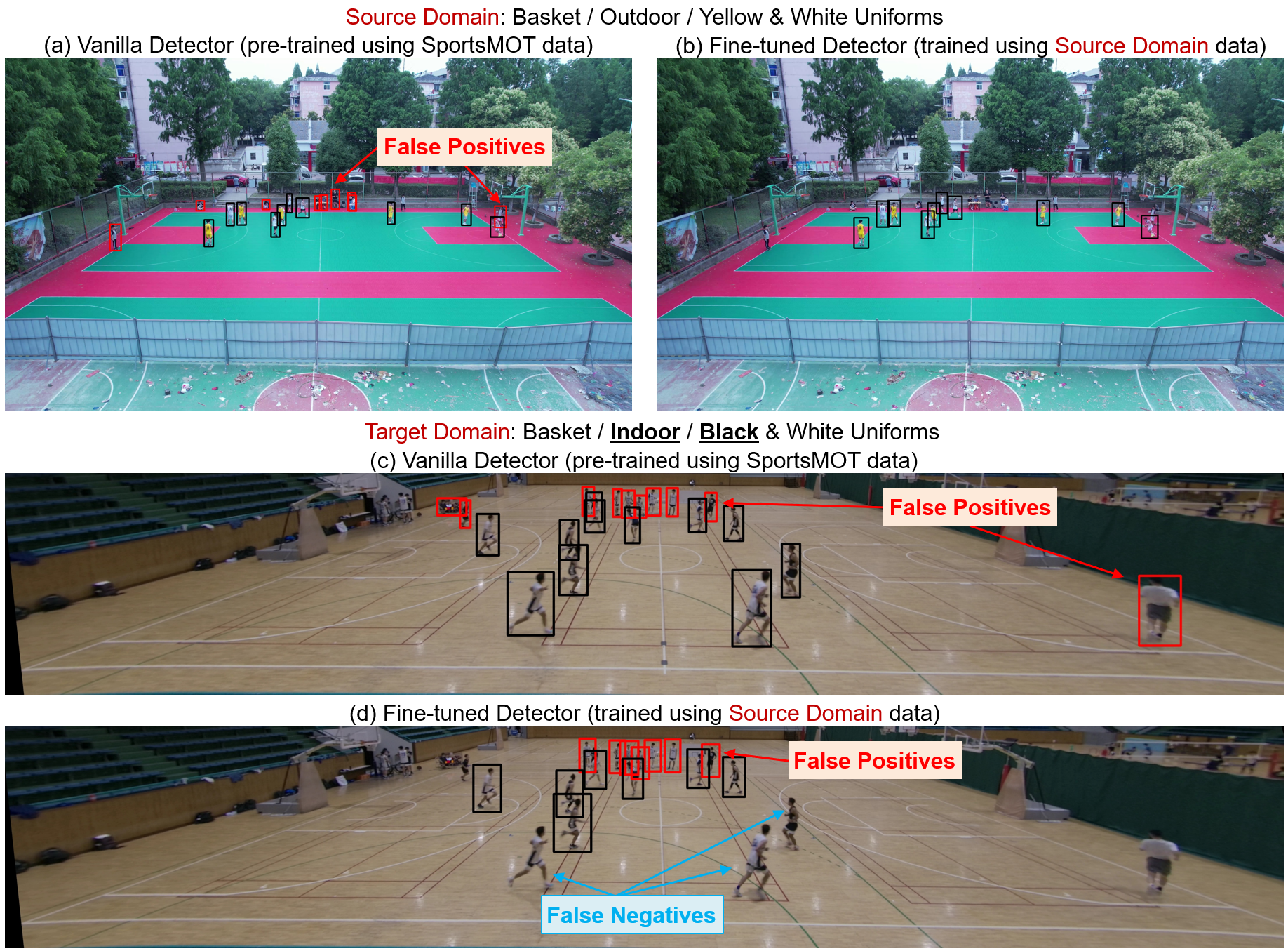}
\caption{Detection results in outdoor (source domain) and indoor (target domain) basketball scenes.
(a) and (c): YOLOX pretrained on SportsMOT.
(b) and (d): The same detector fine-tuned on outdoor match videos.
Red boxes indicate non-player false positives, and blue arrows indicate missed players.}
\label{fig:domain_shift}
\end{figure*}

Deep learning-based video analysis has been used in sports to analyze player movements and match situations~\cite{ref_soccer_who_has_the_ball,ref_multisports,ref_matchvision,ref_basketball_pass_access}.
In these analyses, it is important to know where the players are at a given time and to follow each player's movements throughout the match~\cite{ref_player_tracking_data}.
For example, recording player positions over time makes it possible to analyze individual movement patterns and changes in the team's overall positioning as the match progresses~\cite{ref_player_tracking_data,ref_nba_player_positions,ref_action_valuation_access}.

One method for obtaining player trajectories from video is multi-object tracking (MOT)~\cite{ref_mot_review,ref_motchallenge}.
In tracking-by-detection, a common approach to MOT, objects are detected in each video frame, and detections of the same object are associated across frames.
It assigns a unique tracking ID to each object and uses the associated detections to construct its trajectory.

In MOT tasks for sports videos, it can be difficult to track the same player consistently across frames when players cross paths, occlude one another, or have similar appearances~\cite{ref_sportsmot,ref_soccernet_tracking,ref_basketball_sort}.
To support the development and evaluation of tracking methods under these conditions, sports-specific public datasets such as SportsMOT~\cite{ref_sportsmot} and TeamTrack~\cite{ref_teamtrack} have been developed.
These datasets provide bounding box annotations and individual IDs for the people included as tracking targets.

However, in MOT for sports videos, the people detected and tracked by the model may include individuals outside the scope of the analysis~\cite{ref_sportsmot,ref_basketball_sort,ref_soccernet_tracking}.
For example, in tasks that require detecting and tracking only the players currently taking part in the match, the inclusion of other people in the tracking results is a problem~\cite{ref_trackid3x3}.
Referees, staff, and spectators can also appear in sports videos and may be detected and tracked~\cite{ref_sportsmot,ref_multitask_sports_tracking}.
In particular, referees and players on the bench may have a similar appearance to players on the court or field.
Such similarities make it difficult to correctly identify players based on appearance alone and can reduce tracking accuracy.
Therefore, these tasks require identifying non-player tracks and removing them from the tracking results.

One way to reduce false detections of non-players is to fine-tune the detector using annotated match videos captured in the target environment~\cite{ref_transductive_player_detection,ref_soccernet_tracking}.
This approach is expected to achieve high detection accuracy under filming conditions similar to those of the videos used for fine-tuning.
However, in object detection, domain shift caused by differences in data distributions between training and inference is a common challenge~\cite{ref_domain_adaptive_faster_rcnn}.
In sports videos, detection accuracy may also decrease when filming or match conditions change, such as when different venues or uniforms are encountered.

As an example, Fig.~\ref{fig:domain_shift} shows the detection results of a detector pretrained on SportsMOT before and after fine-tuning on outdoor match videos.
Before fine-tuning, non-players such as spectators and referees are incorrectly detected as players, as shown in (a).
After fine-tuning, players are correctly detected and false detections of non-players are reduced, as shown in (b).
This example illustrates that fine-tuning can improve detection performance within the source domain.
However, such improvements may not generalize to a different recording environment.
Fig.~\ref{fig:domain_shift}(c) shows the detection results of the detector pretrained on SportsMOT without fine-tuning in an indoor match scene.
Although many players are correctly detected, the detector also detects non-players such as referees and spectators.
However, when the detector fine-tuned on outdoor match videos in (b) is applied to the same indoor scene, more players are missed and non-players are still incorrectly detected, as shown in Fig.~\ref{fig:domain_shift}(d).
This may be due to domain shift caused by differences in uniforms and courts.

These examples illustrate that although fine-tuning a detector for a specific filming environment can improve detection accuracy in that environment, its performance may degrade in different environments.
Moreover, environment-specific fine-tuning requires time and computational resources to prepare new training data and train the detector~\cite{ref_semisupervised_player_detection,ref_transductive_player_detection}.
Therefore, rather than relying solely on detector fine-tuning, a method is needed to identify trajectories of players participating in the match from the tracking results.

An existing approach to distinguishing players from other individuals is the Track-ID baseline algorithm~\cite{ref_trackid3x3}.
This method estimates a homography using four manually specified points on the court and applies predefined rules to exclude non-player detections and trajectories based on their positions and continuous presence within the court.
However, it is difficult to reliably distinguish players from non-players based solely on their positions relative to the court, since non-players, such as referees, may also move within the court.
Furthermore, player trajectories vary depending on match situations, and non-players may exhibit motion patterns similar to those of players.
Manually designed rules tend to rely on relatively simple conditions, which may be insufficient to capture such diverse trajectory characteristics.
Although more complex decision rules combining multiple features may be necessary, manually designing such rules and determining appropriate thresholds and feature combinations is challenging.

To address these limitations, we propose a learning-based method for removing non-player trajectories using gradient boosting decision trees (GBDT)~\cite{ref_gradient_boosting}.
GBDT can learn complex decision rules and interactions among features that are difficult to design manually.
However, its effectiveness depends on how well the input features capture differences between player and non-player trajectories.

A key contribution of this study is the design of features that capture group-level characteristics of team sports.
In addition to features extracted from individual trajectories, we introduce features that capture the spatial distribution and collective motion of players.
First, we estimate the player activity area from the foot positions of a set of trajectories likely to contain many player trajectories, which we refer to as the Reference Group.
We then compute the proportion of each trajectory's observed foot positions that fall within the estimated area, which we call the In-Area Observation Ratio.
This provides an important spatial cue for distinguishing player trajectories from non-player trajectories without manually specifying the court location.

We also focus on individual motion relative to group motion.
During a match, players may exhibit similar movement patterns to those of surrounding players, whereas non-players, such as referees and spectators, may exhibit different patterns.
We therefore regard the collective motion of the Reference Group as a proxy for the group motion of players and characterize it using the mean motion vector and mean movement magnitude of the Reference Group.
To capture similarities and differences between individual and group motion, we calculate the agreement in movement direction and the ratio of movement magnitudes between each trajectory and the Reference Group.
These measures are summarized as Relative Motion Statistics (RM-Stats) and Relative Motion Histogram (RM-Hist) for player and non-player classification.

In the proposed method, these features are fed into XGBoost~\cite{ref_xgboost}, a gradient-boosted tree model, to classify each trajectory obtained from tracking as either a player or a non-player trajectory.
The trajectories classified as non-players are then removed.
The proposed method operates as an offline post-processing step after tracking is completed and therefore requires no modifications to the detector or tracker.
Furthermore, it identifies player trajectories from the existing tracking results without requiring manual specification of the court location or homography-based coordinate transformation.

We evaluated the proposed method under four recording conditions using basketball videos from TeamTrack and TrackID3x3.
In within-condition evaluations, combining an individual trajectory feature with the proposed area-based feature increased mean HOTA from 44.41 for No Filtering to 54.87.
In cross-condition transfer evaluations, the proposed method outperformed No Filtering in all four transfer directions without retraining the trajectory classifier using data from the target condition.
The same feature combination increased mean HOTA across the four transfer directions from 45.73 to 55.64.
Furthermore, adding RM-Hist improved mean HOTA in both transfer directions of TrackID3x3.
It also reduced the sample standard deviation of HOTA across different training and validation data splits in the source condition from 2.00 to 0.18 for Outdoor-to-Drone transfer and from 1.18 to 0.24 for Drone-to-Outdoor transfer.

The main contributions of this study are as follows.
\begin{itemize}
    \item \textbf{A learning-based method for removing non-player trajectories using GBDT.}
    The proposed method learns complex decision rules from multiple trajectory features without relying on manually designed filtering rules.

    \item \textbf{Automatic estimation of the player activity area from trajectory information.}
    The proposed method uses the spatial distribution of foot positions to estimate the player activity area and incorporates this spatial information into trajectory filtering without manually specifying the court location.

    \item \textbf{Introduction of features based on individual motion relative to group motion.}
    The proposed features capture the relationship between individual and group motion in terms of movement direction and magnitude for player and non-player classification.
\end{itemize}

\section{Related Work}

\subsection{Multi-Object Tracking in Sports}

Multi-object tracking (MOT) is generally used to analyze player movements in sports videos.
A common approach to MOT is tracking-by-detection~\cite{ref_mot_review}.
In this approach, players are detected in each frame, and their detections are associated across frames to construct trajectories.

Representative tracking-by-detection methods include SORT~\cite{ref_sort} and DeepSORT~\cite{ref_deepsort}.
SORT associates detections using position predictions from a Kalman filter, while DeepSORT additionally incorporates appearance features extracted using deep learning.
ByteTrack~\cite{ref_bytetrack} performs data association using both high- and low-confidence detections.
However, in sports videos, players often move rapidly and irregularly, which can lead to inaccurate position predictions based on linear motion models.
To address this issue, Deep-EIoU~\cite{ref_deepeiou} associates detections by combining ExpansionIoU with deep learning-based appearance features without relying on a Kalman filter.
As a result, Deep-EIoU achieved a HOTA score of 77.2\% on the SportsMOT benchmark, outperforming ByteTrack and other tracking methods evaluated in the study.

Although advances have been made in tracking methods for sports videos, their performance is evaluated with respect to the tracking targets defined in each dataset.

\subsection{Sports Multi-Object Tracking Datasets}

Quantitative evaluation of multi-object tracking (MOT) requires ground-truth (GT) annotations that provide the location and identity of each tracking target in every frame.
Representative MOT datasets include MOTChallenge (e.g., MOT16, MOT17, and MOT20)~\cite{ref_motchallenge}, which focuses on pedestrian tracking, and DanceTrack~\cite{ref_dancetrack}, which focuses on tracking individuals with similar appearances and complex motion patterns.
In the sports domain, various MOT datasets covering different sports and filming conditions are also publicly available.

SportsMOT~\cite{ref_sportsmot}, a representative sports MOT dataset, contains 240 video sequences covering three sports: basketball, volleyball, and soccer.
In SportsMOT, only players within the playing area are annotated as tracking targets, while non-players, such as referees and spectators, are excluded from the annotations.
TeamTrack~\cite{ref_teamtrack} covers three sports: soccer, basketball, and handball, and consists of videos captured using fisheye cameras and drones.
In TeamTrack, only players and balls are annotated, and non-players, such as referees and spectators, are not included in the GT annotations.
TrackID3x3~\cite{ref_trackid3x3} is a dataset for 3x3 basketball that consists of indoor and outdoor videos captured using fixed cameras and drones.
The six players participating in a match are defined as tracking targets, while referees are excluded.
In contrast, SoccerNet-Tracking~\cite{ref_soccernet_tracking}, a dataset for soccer videos, includes not only players, referees, and balls but also medical staff and coaches who enter the pitch as tracking targets.

As these examples illustrate, tracking targets in sports MOT datasets are defined according to the sport and the purpose of the analysis.
When only players participating in a match are defined as tracking targets, non-players present in the video, such as referees, spectators, and coaches, are excluded from the annotations.
However, person detectors may also detect these non-players.
Consequently, tracking-by-detection methods may generate trajectories for both players and non-players.
Therefore, in evaluating MOT performance in sports, it is important to assess not only the accuracy of person detection and association across frames but also whether the method can distinguish between players and other individuals and correctly detect and track only the targets defined in the dataset.

\subsection{Group-Level Characteristics in Team Sports}

In team sports, a player's movements can be closely related to those of both nearby and distant players~\cite{ref_context_motion}.
In this study, we focus on how players are distributed across the playing area and how they move as a group.

The spatial distribution of players can reveal where play is concentrated.
In basketball videos, Quiroga et al.~\cite{ref_basketball_actionness} projected detected player positions onto the court and combined two-dimensional Gaussian distributions centered at these positions to help locate the main action.
In ice hockey, Koshkina et al.~\cite{ref_contrastive_player} applied Gaussian kernel density estimation to player positions across multiple frames to generate a heatmap for each team.
Liu et al.~\cite{ref_context_motion} used both the spatial distribution of players and the movement of regions with high player density to associate tracklets in sports videos.

Players also tend to move together as play unfolds.
In basketball, Bourbousson et al.~\cite{ref_basketball_coordination,ref_basketball_team_coordination} observed that teammates and opponents often moved in the same direction at similar times, particularly along the length of the court.
They also found that the average positions of the two teams tended to move together.
In soccer, Duarte et al.~\cite{ref_player_team_synchrony} found that individual players tended to move in coordination with their team.
Welch et al.~\cite{ref_collective_states} used unit vectors to quantify how closely players' movement directions aligned.
Modeling relationships between players has also improved group activity recognition in volleyball videos~\cite{ref_arg} and trajectory prediction in basketball~\cite{ref_groupnet}.

These findings motivate us to examine whether group-level characteristics can help distinguish player tracks from non-player tracks.
Spectators and staff, for example, may spend little time in the areas where players are active.
Even individuals who enter these areas may differ from players in how they move relative to the group.
We use a reference group of tracks to estimate the area in which players are active and measure how often each track is observed within that area.
We also measure how closely each track's motion aligns with the group's mean motion vector and how far it moves relative to the group average.

\subsection{Non-Player Track Removal in Sports}

In sports videos, person detectors may detect non-players, such as referees and spectators, even when only players are the targets of detection and tracking~\cite{ref_sportsmot,ref_soccernet_tracking}.
The tracker may therefore generate trajectories for both players and non-players.
One method to retain only player trajectories is to distinguish players from non-players based on trajectory characteristics and remove non-player trajectories.

Hu et al.~\cite{ref_basketball_sort} proposed
Basketball-SORT, which uses predefined rules based on
the number of players and their trajectory lengths.
In their method, player positions are transformed into
court coordinates using a homography.
The ten longest trajectories within the court are
selected at the 100th frame, and the generation of
new trajectories is subsequently prohibited.

Yamada et al.~\cite{ref_trackid3x3} proposed TrackID3x3, a dataset for 3x3 basketball.
In their baseline method, they use predefined rules to remove non-player tracks based on the positions of individuals relative to the court.
They first manually specify reference points on the court and use a homography to transform the positions of detected individuals into court coordinates.
The method then excludes detections located more than 3 m outside the court boundary.
It also removes trajectories that do not stay within the court for at least 10 consecutive frames or that remain in specific regions, such as near the endline, for extended periods.

Although these methods can remove non-player trajectories, they require users to manually specify the court location in advance.
They also rely on manually defined rules based on the shape and location of the court.
In contrast, our method uses only the trajectory information obtained from the tracker and requires no prior information about the court location.
We extract features from the tracking results to capture differences in the positions and movements of players and non-players in sports videos.
These features are then used by XGBoost to learn decision rules for classifying each trajectory as either a player or a non-player trajectory.

\section{Methodology}

\subsection{Overview of the Proposed Method}

\begin{figure*}[!t]
\centering
\includegraphics[width=\textwidth,height=.42\textheight,keepaspectratio]{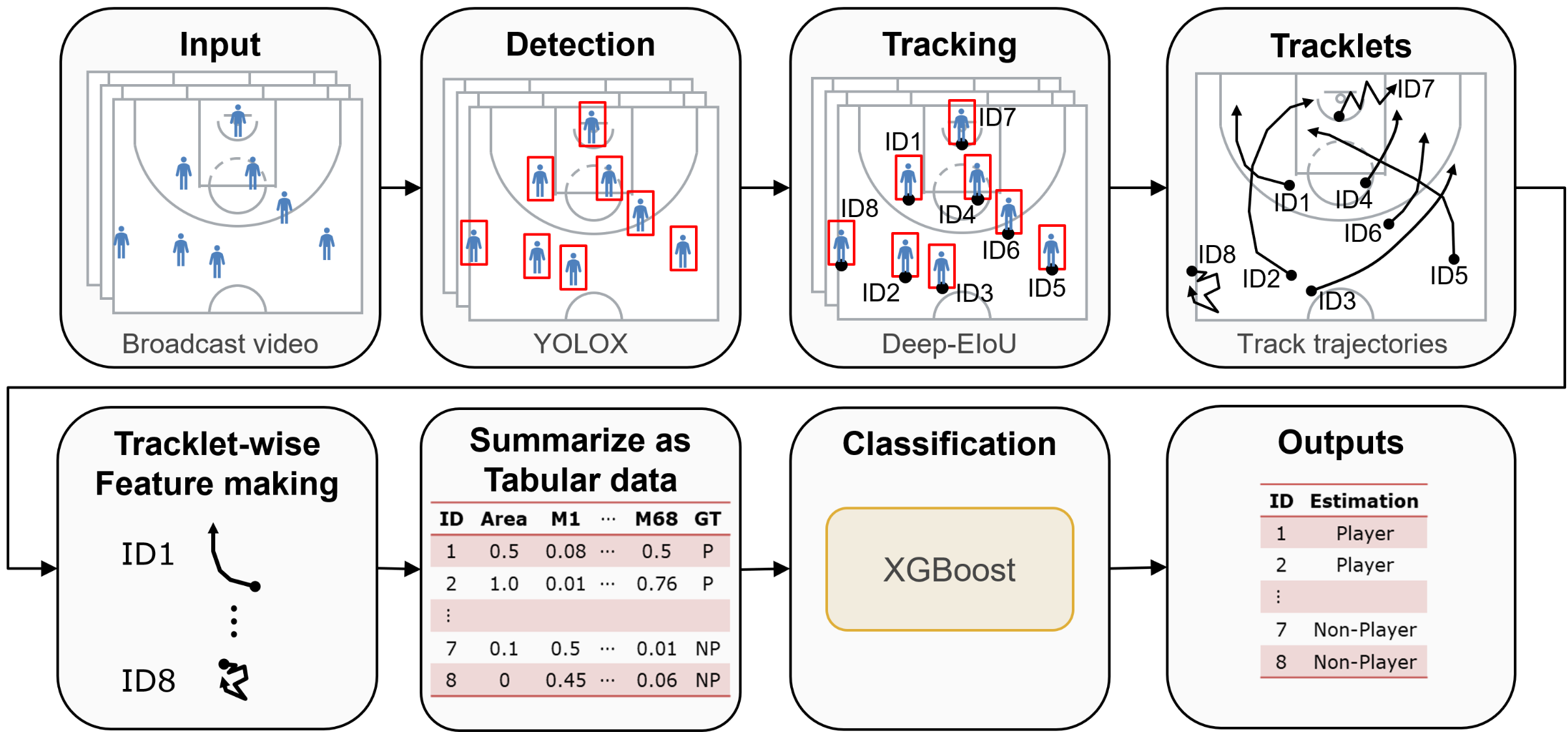}
\caption{Overview of the proposed track-level classification pipeline.
 Features extracted from tracks generated by YOLOX and Deep-EIoU are used by XGBoost for player/non-player classification.
 GT denotes labels used only during training.}
\label{fig:pipeline}
\end{figure*}

In this study, we propose an offline post-processing method to remove non-player trajectories from the results of multi-object tracking in sports videos.
Fig.~\ref{fig:pipeline} illustrates the pipeline of the proposed method.
We detect player candidates in the input video using YOLOX~\cite{ref_yolox}.
We then apply Deep-EIoU~\cite{ref_deepeiou} to associate detections across frames and obtain their trajectories.

Next, we extract features that describe the observation and motion characteristics of each trajectory.
These features capture information from individual trajectories as well as spatial relationships and group motion.
The extracted features are organized into a table, with one row per trajectory.
Using this data, XGBoost classifies each trajectory as belonging to a player or a non-player.
Finally, we retain only player trajectories by removing those classified as non-player trajectories.

\subsection{Detection and Tracking}

We use YOLOX trained on the SportsMOT dataset~\cite{ref_sportsmot} as the player detector and Deep-EIoU as the multi-object tracker to obtain trajectories from the input sports video.

First, YOLOX detects player candidates in each frame and outputs their bounding boxes (BBoxes) and detection confidence scores.
Deep-EIoU then associates these detections across frames and assigns a tracking ID to each individual.
The resulting trajectory information consists of frame numbers, tracking IDs, BBox coordinates, and detection confidence scores.

These trajectories may correspond to both players and non-players, such as referees and spectators.
In the subsequent processing steps, we classify every trajectory as either a player or a non-player trajectory.

\subsection{Track-Level Feature Extraction}

Each trajectory contains information about an individual's positional changes, the number of frames in which the individual is observed, and detection confidence scores.
We use these types of information to compute trajectory-level features that may help distinguish players from non-players.

In team sports, players share the same playing area and move in response to the movements of surrounding players.
Analyzing multiple trajectories together can therefore provide information that cannot be obtained from individual trajectories alone, such as the spatial distribution of the group and the motion of each trajectory relative to the group.
This group-level information may provide additional cues for distinguishing players from non-players.

To incorporate both types of information, we compute two types of features for each trajectory.
Individual Features are computed from the trajectory alone.
Group Features are computed using a Reference Group, which consists of selected trajectories from the same video.
The following subsections describe how these features are computed.

\begingroup
\makeatletter
\def\subparagraph{\@startsection{subparagraph}{5}{0pt}%
  {7pt plus 2pt minus 1pt}{2pt}{\raggedright\bfseries}}
\makeatother
\subsubsection{Individual Features}

Individual Features are computed independently for each trajectory without considering its relationships with other trajectories.
Players and non-players may differ in how long they are observed in the video, their detection confidence scores, and how far they move.
We therefore use the following four types of features, comprising a total of 13 dimensions.

\paragraph{Track Observation Ratio (1-dim)}

Players participating in a match tend to be observed for long periods in the video, whereas trajectories associated with non-players who appear temporarily or with false detections may have shorter observation periods.
Let \(\mathcal{T}_i\) denote the set of frames in which trajectory \(i\) is observed, and let \(T\) denote the total number of frames in the video sequence.
The Track Observation Ratio \(f_{\mathrm{temp}}^{(i)}\) is defined as follows:

\begin{equation*}
f_{\mathrm{temp}}^{(i)} = \frac{|\mathcal{T}_i|}{T}
\end{equation*}

This feature takes values between 0 and 1, with values closer to 1 indicating that the trajectory is observed in a larger proportion of frames in the video sequence.

\paragraph{Detection Confidence Statistics (3-dims)}

A player detector trained on SportsMOT may produce different detection confidence scores for players and non-players.
Let \(q_t^{(i)}\) denote the confidence score of the detection associated with trajectory \(i\) at frame \(t\).
The sequence of observed confidence scores is denoted by
\(\mathcal{C}_i=(q_t^{(i)})_{t\in\mathcal{T}_i}\).
The Detection Confidence Statistics are defined as follows:

\begin{equation*}
\mathbf{f}_{\mathrm{conf}}^{(i)}=
\begin{bmatrix}
Q_{0.9}(\mathcal{C}_i)\\
Q_{0.5}(\mathcal{C}_i)\\
\operatorname{Std}(\mathcal{C}_i)
\end{bmatrix}
\end{equation*}

Here, \(Q_p\) denotes the \(p\)-quantile, and \(\operatorname{Std}\) denotes the sample standard deviation.
These three features capture the overall tendency and variability of detection confidence scores throughout each trajectory.

\paragraph{30-Frame Displacement Statistics (3-dims)}

During a match, players move within the playing area, whereas non-players, such as spectators and staff members, may remain in the same location.
To capture differences in displacement over a fixed time interval, we compute the change in position over 30 frames for each trajectory.
Let \((x_t^{(i)}, y_t^{(i)})\) denote the coordinates of the upper-left corner of the BBox associated with trajectory \(i\) at frame \(t\).
The 30-frame displacement \(d_t^{(i)}\) is computed as follows:

\begin{equation*}
d_t^{(i)}=
\sqrt{
(x_t^{(i)}-x_{t-30}^{(i)})^2+
(y_t^{(i)}-y_{t-30}^{(i)})^2
}
\end{equation*}

If trajectory \(i\) is not observed at frame \(t-30\), the displacement at frame \(t\) is not computed.
We calculate the mean, standard deviation, and maximum of the resulting displacement values and use them as three features.

\begin{figure*}[!t]
\centering
\includegraphics[width=\textwidth,height=.42\textheight,keepaspectratio]{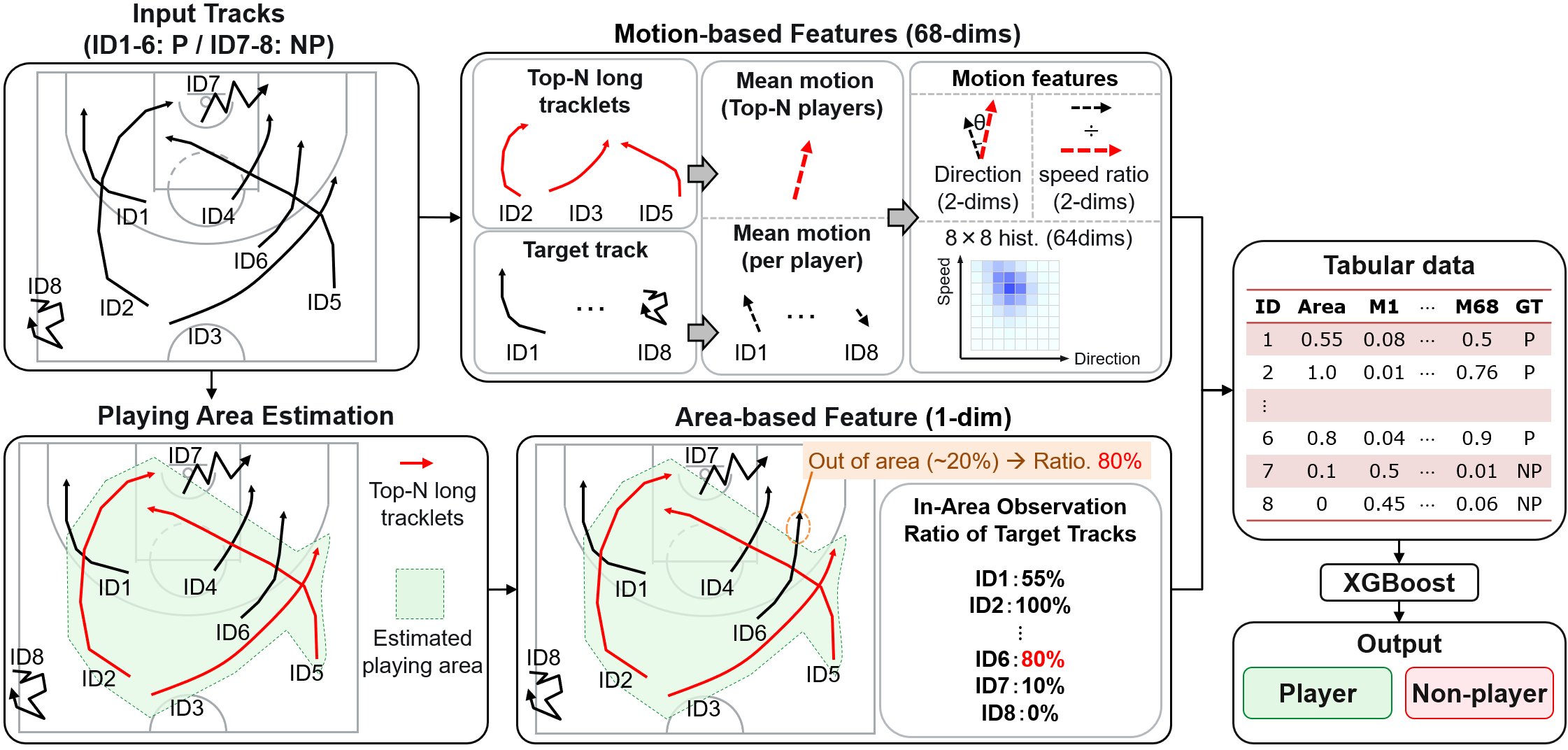}
\caption{Overview of area- and motion-based feature extraction using a Reference Group.
 The example shows the 69-dimensional group feature set (E, F, and G).
 The reference tracks are used to estimate the player activity region and characterize each target track’s motion relative to the group.
 The extracted features are used by XGBoost for player/non-player classification.}
\label{fig:reference_set_features}
\end{figure*}

\paragraph{Frame-to-Frame Displacement Statistics (6-dims)}

In addition to displacement over a fixed time interval, we use frame-to-frame changes in position to characterize each trajectory.
This allows us to capture sudden movements that may be difficult to detect using displacement over a longer time interval alone.
Let \((x_t^{(i)}, y_t^{(i)})\) denote the coordinates of the upper-left corner of the BBox associated with trajectory \(i\) at frame \(t\).
The displacement along each axis between consecutive frames is computed as follows:

\begin{equation*}
\begin{aligned}
\Delta x_t^{(i)} &= |x_t^{(i)}-x_{t-1}^{(i)}|, \qquad
\Delta y_t^{(i)} &= |y_t^{(i)}-y_{t-1}^{(i)}|.
\end{aligned}
\end{equation*}

If trajectory \(i\) is not observed at frame \(t-1\), the displacement at frame \(t\) is not computed.
Let \(\mathcal{D}_{x,i}\) and \(\mathcal{D}_{y,i}\) denote the resulting sequences of displacements along the \(x\)- and \(y\)-axes, respectively.
The Frame-to-Frame Displacement Statistics are defined as follows:

\begin{equation*}
\begin{aligned}
\mathbf{f}_{x}^{(i)} &=
\begin{bmatrix}
Q_{0.9}(\mathcal{D}_{x,i})\\
Q_{0.5}(\mathcal{D}_{x,i})\\
\operatorname{Std}(\mathcal{D}_{x,i})
\end{bmatrix},
&
\mathbf{f}_{y}^{(i)} &=
\begin{bmatrix}
Q_{0.9}(\mathcal{D}_{y,i})\\
Q_{0.5}(\mathcal{D}_{y,i})\\
\operatorname{Std}(\mathcal{D}_{y,i})
\end{bmatrix}
\end{aligned}
\end{equation*}

These six features capture the overall tendency and variability of frame-to-frame displacements along each axis.

For displacement-based features, if no pairs of observations satisfy the calculation conditions or if the statistics cannot be computed, the corresponding feature values are treated as missing values (NaN) and passed directly to the classifier.

\subsubsection{Group Features}

The Individual Features described in the previous section represent information obtained from each trajectory independently.
In contrast, by using multiple trajectories, we can also derive features that describe the area in which players are active and the motion of each trajectory relative to group motion.
Fig.~\ref{fig:reference_set_features} provides an overview of the process from Group Features extraction to track-level classification.

\paragraph{Reference Group}

Computing Group Features requires a set of trajectories that captures the spatial distribution and motion of players.
We therefore select a subset of the tracked trajectories that is likely to contain many player trajectories and define it as the Reference Group.
Using this group, we compute the Area-based Feature based on the estimated player activity area and the Motion-based Features that describe each trajectory's motion relative to the group.

First, we represent the position of each individual in each frame by the foot position, defined as the bottom center of the BBox.
Let \((x, y)\), \(w\), and \(h\) denote the coordinates of the upper-left corner, the width, and the height of the BBox, respectively.
The foot position \((\mathrm{foot}_x, \mathrm{foot}_y)\) is computed as follows:

\begin{equation*}
{foot}_{x}=\lfloor x+\frac{w}{2}\rfloor ,\qquad {foot}_{y}=\lfloor y+h\rfloor 
\end{equation*}

Here, \(\left\lfloor \cdot \right\rfloor\) denotes the floor function.
The resulting foot positions are used both to construct the Reference Group and to compute the Area-based Feature and Motion-based Features described below.

To reduce small fluctuations in the detected positions, we apply a moving average with a window size of \(W=5\) to the foot positions of each trajectory.
Let \(\overline{\boldsymbol{p}}_k\) denote the \(k\)-th smoothed foot position.
The motion vector \(\boldsymbol{v}_k\) is computed as follows:

\begin{equation*}
\boldsymbol{v}_k =
\overline{\boldsymbol{p}}_k -
\overline{\boldsymbol{p}}_{k-S}
\end{equation*}

Here, \(S=5\) denotes the interval between observation points within a trajectory rather than the difference in frame numbers.
At the beginning of each trajectory, the moving average is computed using only the available observation points.
If the position \(S\) observation points earlier is unavailable, the motion vector is set to zero.
To prevent small positional fluctuations from being interpreted as movement, motion vectors with a magnitude of 5.0 px or less are also set to zero.

During a match, players move within the playing area, whereas non-players, such as spectators and staff members, may remain in the same location.
The total displacement of each trajectory may therefore provide a useful cue for preferentially selecting player trajectories.
For each trajectory, we compute the total displacement by summing the magnitudes of all motion vectors over its observation period.
The \(N\) trajectories with the largest total displacement values are selected as the Reference Group.
We set \(N\) to the number of players simultaneously participating in the game: 10 for 5-on-5 basketball and 6 for 3-on-3 basketball.
If the video sequence contains fewer than \(N\) trajectories, all trajectories are selected.

The resulting Reference Group is used to compute both the Area-based Feature and the Motion-based Features described below.
The Reference Group is constructed separately for each video sequence.
When computing features for a trajectory in the Reference Group, we retain that trajectory in the group.
\FloatBarrier
\begin{figure*}[!t]
\centering
\includegraphics[width=\textwidth,height=.42\textheight,keepaspectratio]{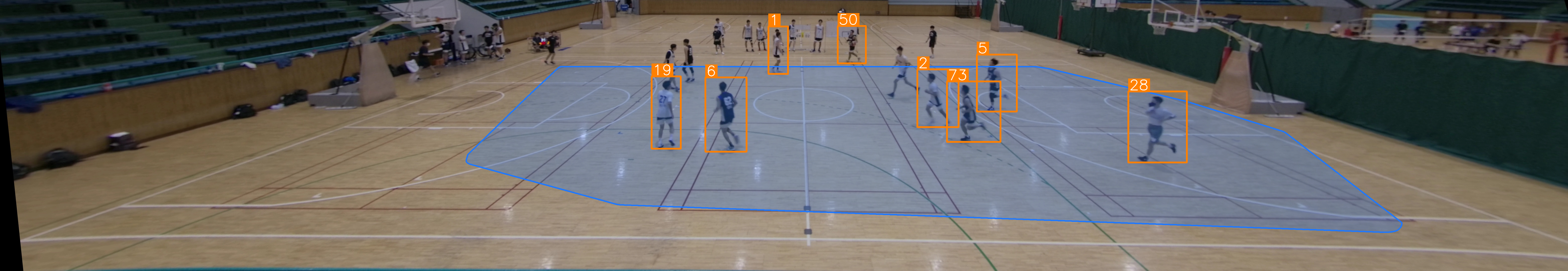}
\caption{Example of an automatically estimated player activity region.
 The blue region shows the estimated area, orange boxes indicate reference-track positions in the displayed frame, and numbers denote track IDs.}
\label{fig:estimated_playing_area}
\end{figure*}

\paragraph{Area-based Feature (1-dim)}

In team sports such as basketball and soccer, players play within the playing area, whereas non-players, such as spectators, coaches, and staff members, are mainly located outside this area and rarely enter it during a match.
Thus, players and non-players may occupy different regions in the video.
By estimating the area in which players are active, we can define a feature that measures how closely the positions of each trajectory match the player activity area.

To estimate this area, we use the spatial distribution of foot positions from the trajectories in the Reference Group.
Since multiple players share the same playing area, regions covered by multiple reference trajectories may provide useful cues for estimating the player activity area.

First, we create a binary mask in the image coordinate system for each trajectory in the Reference Group.
On each mask, we draw an ellipse centered at each foot position to record the area covered by the trajectory.
To account for the apparent size of each individual in the image, the size of each ellipse is determined by the BBox height \(h\) at the corresponding frame.
Specifically, the horizontal and vertical radii of each ellipse are set to \(\alpha h\) and \(\alpha h/\rho\), respectively, where \(\alpha=0.15\) and \(\rho=8\).

Even when multiple ellipses from the same trajectory overlap, the binary mask value remains 1.
This prevents the mask value at a particular location from increasing with the number of observations when a trajectory remains at that location for an extended period.

Subsequently, Gaussian smoothing is applied to each binary mask, and the resulting masks are summed to generate a heatmap.
The heatmap \(H\) is computed as follows:

\begin{equation*}
H(u)=\sum_{i\in R}(G_\sigma * M_i)(u)
\end{equation*}

Here, \(u\) denotes a pixel location in the image, \(R\) denotes the set of trajectory indices in the Reference Group, and \(M_i\) denotes the binary mask of trajectory \(i\).
In addition, \(G_\sigma\) denotes a Gaussian kernel with a standard deviation of \(\sigma=10\,\mathrm{px}\), and \(*\) denotes the convolution operation.
As a result, heatmap values tend to be higher at locations near which multiple reference trajectories have passed.

Next, we extract pixels whose heatmap values exceed a threshold of \(\tau=1.0\).
This thresholding process extracts regions covered by multiple nearby reference trajectories while excluding regions covered by only a single reference trajectory.
To fill small gaps in the extracted regions, we apply morphological closing using a \(5\times5\) kernel.
After closing, we construct a single convex hull from all the outer contour points of the resulting regions and define it as the Estimated Playing Area.
Fig.~\ref{fig:estimated_playing_area} shows an example of the Estimated Playing Area obtained from an actual basketball video.

Finally, for each trajectory, we calculate the proportion of observed foot positions that fall within the Estimated Playing Area.
We call this proportion the In-Area Observation Ratio.
For trajectory \(j\), the In-Area Observation Ratio \(a_j\) is computed as follows:

\begin{equation*}
a_j = \frac{\sum_{t\in\mathcal{T}_j} 1\bigl(p_t^{(j)}\in A\bigr)}
{|\mathcal{T}_j|}
\end{equation*}

Here, \(\mathcal{T}_j\) denotes the set of frames in which trajectory \(j\) is observed, \(p_t^{(j)}\) denotes its foot position at frame \(t\), and \(A\) denotes the Estimated Playing Area.
In addition, \(1(\cdot)\) denotes the indicator function, which returns 1 if the condition is satisfied and 0 otherwise.
This feature ranges from 0 to 1, and values closer to 1 indicate that most of the observed foot positions lie within the Estimated Playing Area.
If the playing area cannot be estimated, the In-Area Observation Ratio is treated as a missing value (NaN).

\paragraph{Motion-based Features}

In team sports, players move in response to the progression of the match and the movements of surrounding players.
For example, in basketball, multiple players often move in the same direction across the court during transitions between offense and defense.
In contrast, non-players do not necessarily move in response to the progression of the match.
Therefore, how each individual moves relative to the group of players may provide useful cues for distinguishing players from non-players.

To capture such relative motion, we compare the motion of each trajectory selected for feature extraction (hereafter, the target trajectory) with that of the Reference Group at each frame.
Specifically, we measure the directional agreement between the target trajectory's motion vector and the group's mean motion vector, and compute the ratio of the target trajectory's movement magnitude to the group's mean movement magnitude.
We use these two measures to construct the Motion-based Features.

First, we use the motion vectors computed during the selection of the Reference Group to calculate the mean motion vector and mean movement magnitude of the reference group at each frame.
Let \(R_t\) denote the set of reference trajectories observed at frame \(t\), \(n_t\) denote the number of these trajectories, and \(\boldsymbol{v}_t^{(i)}\) denote the motion vector of reference trajectory \(i\).
The mean motion vector \(\boldsymbol{V}_t\) and the mean movement magnitude \(\overline{s}_t\) are computed as follows:

\begin{equation*}
\boldsymbol{V}_t=\frac{1}{n_t}\sum_{i\in R_t}\boldsymbol{v}_t^{(i)},
\qquad
\overline{s}_t=\frac{1}{n_t}\sum_{i\in R_t}\left\lVert\boldsymbol{v}_t^{(i)}\right\rVert_2
\end{equation*}

The mean motion vector \(\boldsymbol{V}_t\) represents the overall movement tendency of the reference group.
In contrast, the mean movement magnitude \(\overline{s}_t\) represents how much the reference group moves regardless of individual movement directions.
These two measures allow us to compare the movement direction and magnitude of the target trajectory with those of the reference group separately.
If no reference trajectories are observed at frame \(t\) (\(n_t=0\)), both \(\boldsymbol{V}_t\) and \(\overline{s}_t\) are set to zero.

Next, we compare the motion of the target trajectory with that of the reference group at the same frame.
Let \(\boldsymbol{v}_t^{(j)}\) denote the motion vector of target trajectory \(j\) at frame \(t\).
The agreement in movement direction \(c_t^{(j)}\) and the ratio of movement magnitudes \(r_t^{(j)}\) between the target trajectory and the reference group are computed as follows:

\begin{equation*}
c_t^{(j)}=
\frac{\boldsymbol{v}_t^{(j)}\cdot\boldsymbol{V}_t}
{\left\lVert\boldsymbol{v}_t^{(j)}\right\rVert_2
\left\lVert\boldsymbol{V}_t\right\rVert_2+\varepsilon},
\qquad
r_t^{(j)}=
\frac{\left\lVert\boldsymbol{v}_t^{(j)}\right\rVert_2}
{\overline{s}_t+\varepsilon}
\end{equation*}

Here, \(\|\cdot\|_2\) denotes the Euclidean norm, and \(\varepsilon=10^{-6}\) is a constant used to prevent division by zero.
The agreement in movement direction ranges from \(-1\) to \(1\).
Values closer to \(1\) indicate that the target trajectory moves in a direction similar to that of the reference group, whereas values closer to \(-1\) indicate movement in the opposite direction.

In contrast, the ratio of movement magnitudes \(r_t^{(j)}\) represents how much the target trajectory moves relative to the mean movement magnitude of the reference group.
A value close to \(1\) indicates similar movement magnitudes, while values greater than or less than \(1\) indicate that the target trajectory moves more or less than the reference group on average, respectively.

By computing these two values at each observed frame, we can represent the motion of the target trajectory relative to the reference group as time series.
Since the number of observed frames varies across trajectories, we convert these time series into fixed-dimensional feature vectors for trajectory-level classification.
Specifically, we construct two types of features: Relative Motion Statistics (RM-Stats) based on statistical measures and Relative Motion Histogram (RM-Hist) based on a two-dimensional histogram.

\subparagraph*{(i) Relative Motion Statistics (4-dims)}

We compute the mean and standard deviation of both the agreement in movement direction \(c_t^{(j)}\) and the ratio of movement magnitudes \(r_t^{(j)}\) over the observation period of the target trajectory.
The means indicate the motion tendencies of the target trajectory relative to the reference group, while the standard deviations indicate the variation in these values across observed frames.
These four statistical measures form the RM-Stats.

\subparagraph*{(ii) Relative Motion Histogram (64-dims)}

The RM-Stats describes the agreement in movement direction and the ratio of movement magnitudes separately.
However, these statistical measures do not capture how the two values are combined within each frame.
To capture the joint distribution of these values, we construct a two-dimensional histogram.

Specifically, we divide the ranges of \(c_t^{(j)}\) and \(r_t^{(j)}\) into eight bins each.
We then count the number of observed frames that fall into each bin of the \(8\times8\) histogram.
Table~\ref{tab:t01} shows the bin boundaries.

Next, we normalize the histogram by dividing the count in each bin by the total number of observed frames of the target trajectory.
The normalized histogram is then flattened into a 64-dimensional feature vector, which we call the RM-Hist.
This feature represents the proportion of observed frames corresponding to each combination of movement direction and magnitude relative to the reference group.

\begin{table}[!t]
\caption{BIN EDGES FOR RELATIVE MOTION HISTOGRAM}
\label{tab:t01}
\centering
\small
\setlength{\tabcolsep}{3pt}
\renewcommand{\arraystretch}{1.1}
\begin{adjustbox}{max width=\linewidth}
\begin{tabular}{c*{9}{c}}
\hline
Variable & \multicolumn{9}{c}{Bin edges} \\
\hline
\(c_t^{(j)}\)
& \(-\infty\) & \(-0.75\) & \(-0.5\) & \(-0.25\)
& 0 & 0.25 & 0.5 & 0.75 & \(\infty\) \\
\(r_t^{(j)}\)
& \(-\infty\) & 0.25 & 0.5 & 0.75
& 1.0 & 1.5 & 2.0 & 2.5 & \(\infty\) \\
\hline
\end{tabular}
\end{adjustbox}
\end{table}

\endgroup
\subsection{Feature-Based Track Classification}

The features described in the previous section capture different types of information for distinguishing players from non-players.
This information includes observation duration, detection confidence, movement magnitude, spatial relationships with the playing area, and motion relative to the reference group.
However, manually designing classification rules that account for interactions between multiple features is difficult.
Therefore, we use a machine learning classifier to learn classification rules based on multiple features.

First, we organize the extracted features into tabular data, with each trajectory as a sample and each feature as an input variable.
We use XGBoost \cite{ref_xgboost}, a type of gradient boosting decision tree (GBDT) algorithm, as the classifier.
By combining multiple decision trees, XGBoost can learn nonlinear decision rules and capture interactions between features.
As described in the previous section, some features have missing values when the conditions for their computation are not met.
XGBoost can also handle these missing values.

To train the classifier, we use the features and the ground-truth label of each trajectory.
Players are labeled as 1 and non-players as 0.
The label generation procedure and training settings are described in Section IV.

During inference, we input the features of each trajectory into the trained classifier to obtain the predicted probability of the player class.
Trajectories with a predicted probability of 0.5 or higher are classified as players, and the others are classified as non-players.
We then remove all detections associated with the tracking IDs of non-player trajectories.
Only trajectories classified as players are retained in the final tracking results.

Note that we classify all trajectories obtained from the tracking process, not just those in the Reference Group.
Therefore, the number of retained trajectories is not limited to \(N\), which is used to construct the Reference Group.

\section{Experimental Setup}

\subsection{DATASET}

To evaluate the effectiveness of the proposed method, we conduct experiments using basketball videos from TeamTrack and TrackID3x3.
This section describes the characteristics of the datasets, how the video sequences are constructed, and how the data are split into training, validation, and test sets.

\subsubsection{DATASET CHARACTERISTICS}

TeamTrack is a dataset covering three sports: soccer, basketball, and handball, while TrackID3x3 focuses on 3-on-3 basketball.
In this study, we use basketball videos from these datasets that contain non-players and cover four different recording conditions in terms of recording environment and camera viewpoint.
For TrackID3x3, we use the officially provided Outdoor and Drone subsets, referred to as TrackID3x3 Outdoor and TrackID3x3 Drone, respectively.
For TeamTrack, we use basketball videos captured from a side view and refer to those recorded indoors and outdoors as TeamTrack Indoor and TeamTrack Outdoor, respectively.

\begin{table*}[b]
\caption{Summary of video sequences used in the experiments}
\label{tab:dataset_summary}
\centering
\normalsize
\renewcommand{\arraystretch}{1.0}
\begin{tabular}{lcccc}
\hline
\makecell[c]{Condition} &
\makecell[c]{Original dataset\\sequences} &
\makecell[c]{Experimental\\sequences} &
\makecell[c]{Duration range (s)} &
\makecell[c]{Total duration (min)} \\
\hline
TeamTrack Indoor   & 10 & 4  & 36.0--216.0  & 6.00 \\
TeamTrack Outdoor  & 50 & 8  & 30.0--611.8  & 24.15 \\
TrackID3x3 Drone   & 51 & 34 & 20.6--199.0  & 32.64 \\
TrackID3x3 Outdoor & 12 & 12 & 357.1--442.6 & 79.65 \\
\hline
Total & 123 & 58 & -- & 142.44 \\
\hline
\end{tabular}
\end{table*}

TeamTrack Indoor consists of side-view videos recorded at an indoor basketball court using a camera with a fisheye lens.
Lens distortion was corrected during dataset construction~\cite{ref_teamtrack}.
In contrast, TeamTrack Outdoor consists of side-view videos captured by a drone at an outdoor basketball court.

TrackID3x3 Outdoor consists of videos recorded using a fixed smartphone camera installed at an outdoor 3-on-3 basketball court on a university campus.
TrackID3x3 Drone, on the other hand, consists of videos captured by a drone from an elevated side view of an outdoor court on a university campus.
In addition, no ground-truth annotations of the playing area are provided for this recording condition~\cite{ref_trackid3x3}.

Thus, the videos used for evaluation differ in recording environment, camera viewpoint, and recording equipment.
For all four recording conditions, we apply the proposed method without additional camera calibration or homography-based coordinate transformation.

\subsubsection{Video Sequence Construction}

Table~\ref{tab:dataset_summary} shows the number of videos before and after processing and the duration of the video sequences used in the experiments for each recording condition.

In TeamTrack, the original game videos are divided into clips with an average duration of approximately 30 seconds, including some as short as 1.7 seconds (50 frames).
Our method uses information such as the observation duration and total displacement of trajectories, as well as the spatial distribution of multiple trajectories over the entire video sequence.
Capturing player activity areas and group motion tendencies requires observing player movements over a sufficiently long period.
Therefore, we join temporally continuous clips to construct longer video sequences, allowing us to evaluate the proposed method under more realistic game conditions.

In TeamTrack, each clip name contains information corresponding to its start and end times.
Using this information, we join clips in chronological order when the end time of one clip matches the start time of the next.
To maintain the independence of the training, validation, and test sets, we perform this process separately within each subset of the official data split.
Therefore, even temporally continuous clips are treated as separate video sequences if they belong to different subsets.
After checking the continuity of ground-truth IDs across clip boundaries, we retain the original IDs without modification.

Person detection and tracking are performed on the video sequences after the clips are joined.
Through this process, we construct four video sequences from 10 clips for TeamTrack Indoor and eight video sequences from 50 clips for TeamTrack Outdoor.

For TrackID3x3, we do not join video sequences.
However, TrackID3x3 Drone contains short video sequences that may not provide enough information to capture player activity areas and group motion tendencies.
Therefore, we exclude 17 sequences whose maximum frame number in the detection results is less than 600 (corresponding to less than 20 seconds at 30 fps) and use the remaining 34 sequences.
For TrackID3x3 Outdoor, we use all 12 sequences.

\subsubsection{DATA SPLIT}

To train the classifier, select hyperparameters, and evaluate tracking performance, we divide each dataset into training, validation, and test sets.

For TeamTrack, we follow the official data split provided by the dataset.
Table~\ref{tab:t03} shows the number of video sequences in each subset after joining the clips.

\begin{table}[!t]
\caption{DATASET SPLIT FOR TEAMTRACK}
\label{tab:t03}
\centering
\normalsize
\setlength{\tabcolsep}{4pt}
\begin{adjustbox}{max width=\linewidth}
\begin{tabular}{lcccc}
\hline
Condition & Training & Validation & Test & Total \\
\hline
Indoor & 2 & 1 & 1 & 4 \\
Outdoor & 4 & 2 & 2 & 8 \\
\hline
\end{tabular}
\end{adjustbox}
\end{table}

In contrast, TrackID3x3 does not provide an official split into training, validation, and test sets.
Therefore, we divide the video sequences of Outdoor and Drone into four groups each and perform a four-fold evaluation.

For Outdoor, each group consists of three consecutive sequences in recording order, while for Drone, the groups are formed based on recording sessions.
Table~\ref{tab:t04} shows the composition of each group.
Of the four groups, two are used for training, one for validation, and the remaining one for testing.
Table~\ref{tab:t05} shows the group assignment for each fold.
By changing the group assignment across folds, each group is used once as the test set.

For both datasets, the training set is used to train the classifier, the validation set is used to select hyperparameters, and the test set is used only for the final performance evaluation with the trained classifier.

\begin{table}[!t]
\caption{GROUP ASSIGNMENT FOR TRACKID3x3}
\label{tab:t04}
\centering
\normalsize
\setlength{\tabcolsep}{4pt}
\renewcommand{\arraystretch}{0.9}
\begin{adjustbox}{max width=\linewidth}
\begin{tabular}{lcc}
\hline
Group & Outdoor & Drone \\
\hline
A & IMG\_0104–0106 & 1\_1 \\
B & IMG\_0107–0109 & 4-1 \\
C & IMG\_0110–0112 & 5-1 \\
D & IMG\_0113–0115 & 6-1 \\
\hline
\end{tabular}
\end{adjustbox}
\end{table}

\begin{table}[!t]
\caption{FOUR-FOLD EVALUATION PROTOCOL FOR TRACKID3x3}
\label{tab:t05}
\centering
\normalsize
\renewcommand{\arraystretch}{0.9}
\setlength{\tabcolsep}{4pt}
\begin{adjustbox}{max width=\linewidth}
\begin{tabular}{lccc}
\hline
Fold & Training & Validation & Test \\
\hline
1 & C, D & B & A \\
2 & D, A & C & B \\
3 & A, B & D & C \\
4 & B, C & A & D \\
\hline
\end{tabular}
\end{adjustbox}
\end{table}

\subsection{Ground-Truth Label Generation}

Training XGBoost requires track-level labels indicating whether each trajectory corresponds to a player or a non-player.
However, the datasets provide frame-level ground-truth bounding boxes and individual IDs only for players, while non-players are not annotated.
Therefore, we automatically generate trajectory-level labels based on the IoU between tracked bounding boxes and ground-truth bounding boxes of players.

First, at each frame, we compute the Intersection over Union (IoU) between each tracked bounding box and the ground-truth bounding boxes in the same frame.
If at least one ground-truth bounding box has an IoU of 0.3 or higher, we assign a label of 1 (player).
Otherwise, we assign a label of 0 (non-player).

Next, we assign the most frequent label across the observed frames of each trajectory as its ground-truth label.
For example, if a trajectory is observed in 100 frames, with 80 frames labeled as 1 and 20 frames labeled as 0, its ground-truth label is 1.
In this way, each trajectory is assigned a single label based on its frame-level labels.
Table~\ref{tab:t06} shows the distribution of the generated labels.

The generated labels are used to train XGBoost, evaluate trajectory-level classification performance, and construct the GT-Derived Oracle.

Even if a trajectory contains detections of both players and non-players due to ID switches or other factors, a single label is assigned to the entire trajectory.
Therefore, the automatically generated labels do not necessarily reflect the correct player or non-player status at every frame.

\begin{table}[!t]
\caption{Distribution of automatically generated track-level labels over all sequences (training, validation, and test)}
\label{tab:t06}
\centering
\normalsize
\setlength{\tabcolsep}{4pt}
\begin{adjustbox}{max width=\columnwidth}
\begin{tabular}{lccc}
\hline
Condition & Total tracks & Player & Non-player \\
\hline
TeamTrack Indoor & 832 & 385 & 447 \\
TeamTrack Outdoor & 3,459 & 1,102 & 2,357 \\
TrackID3x3 Outdoor & 5,639 & 1,689 & 3,950 \\
TrackID3x3 Drone & 2,685 & 913 & 1,772 \\
\hline
\end{tabular}
\end{adjustbox}
\end{table}

\subsection{Bounding Box Size Correction}

In some video sequences of the datasets used in this study, we observed systematic differences in width and height between tracked bounding boxes and ground-truth bounding boxes.
These differences are likely due to differences between the annotation criteria of the datasets and the bounding box sizes produced by the detector.
Such differences may reduce the IoU between bounding boxes even when the locations of the tracked objects are approximately correct, potentially affecting label generation and tracking performance evaluation.
Therefore, we adjust the sizes of the tracked bounding boxes without modifying the ground-truth bounding boxes.

Bounding box size correction is performed after tracking with Deep-EIoU, without modifying the internal processing of the detector or tracker.
The corrected tracking results are used for feature extraction, label generation as described in the previous section, and tracking performance evaluation.

Group Features use the bottom center of each bounding box as the foot position of a person.
We therefore scale the width and height of each bounding box while keeping its bottom center fixed.
Let \((x,y)\) denote the top-left coordinates of the original bounding box, \(w\) and \(h\) denote its width and height, and \(s_w\) and \(s_h\) denote the scaling factors for the width and height, respectively.
The top-left coordinates \((x',y')\), width \(w'\), and height \(h'\) of the corrected bounding box are computed as follows:

\begin{equation*}
w'=s_w w,\qquad h'=s_h h
\end{equation*}

\begin{equation*}
x'=x+\frac{(1-s_w)w}{2},\qquad
y'=y+(1-s_h)h
\end{equation*}

This correction allows us to adjust the width and height of each bounding box while preserving its bottom-center position.
Table~\ref{tab:t07} shows the scaling factors and the video sequences to which the correction is applied for each recording condition.

For TeamTrack Indoor and TeamTrack Outdoor, we apply the same scaling factors to all video sequences within each recording condition.
For TrackID3x3 Outdoor, we visually inspect the tracked bounding boxes by overlaying them with the ground-truth bounding boxes.
Based on this inspection, we select five sequences (IMG\_0110, IMG\_0111, IMG\_0112, IMG\_0113, and IMG\_0115) that show clear differences in bounding box size and apply the same scaling factors to these sequences.
No bounding box size correction is applied to the remaining seven sequences or to any of the 34 TrackID3x3 Drone sequences.

The video sequences requiring correction and the scaling factors are determined through visual inspection of the bounding boxes, without tuning based on evaluation metrics such as HOTA or classification performance.
The same correction settings are applied to all compared methods.

\begin{table}[!t]
\caption{Bounding box size correction settings for each shooting condition}
\label{tab:t07}
\centering
\normalsize
\setlength{\tabcolsep}{4pt}
\begin{adjustbox}{max width=\linewidth}
\begin{tabular}{lccc}
\hline
Condition &
\makecell[c]{Width scale\\\(s_w\)} &
\makecell[c]{Height scale\\\(s_h\)} &
\makecell[c]{Rescaled\\sequences} \\
\hline
TeamTrack Indoor & 1.40 & 1.05 & 4/4 \\
TeamTrack Outdoor & 1.40 & 1.05 & 8/8 \\
TrackID3x3 Outdoor & 1.25 & 1.05 & 5/12 \\
TrackID3x3 Drone & 1.00 & 1.00 & 0/34 \\
\hline
\end{tabular}
\end{adjustbox}
\end{table}

\subsection{Implementation Details}

\begin{table}[!t]
\caption{XGBOOST HYPERPARAMETER SEARCH RANGES}
\label{tab:t08}
\centering
\small
\setlength{\tabcolsep}{4pt}
\begin{adjustbox}{max width=\linewidth}
\begin{tabular}{lcc}
\hline
Parameter & Type & Range \\
\hline
learning\_rate & float & 0.01–0.3 \\
n\_estimators & int & 400–2000 \\
max\_depth & int & 3–10 \\
min\_child\_weight & int & 1–10 \\
gamma & float & 0–0.1 \\
subsample & float & 0.5–1.0 \\
colsample\_bytree & float & 0.5–1.0 \\
lambda (L2) & float & 1e\ensuremath{-}8–1.0 (log) \\
alpha (L1) & float & 1e\ensuremath{-}8–1.0 (log) \\
\hline
\end{tabular}
\end{adjustbox}
\end{table}

For person detection and tracking, we use YOLOX \cite{ref_yolox} and Deep-EIoU \cite{ref_deepeiou}, as described in Section III-B.
For YOLOX and the Re-ID model used in Deep-EIoU, we use the pretrained weights officially provided by Deep-EIoU \cite{ref_deepeiou_repo} without further training on the datasets used for evaluation.
We use the same detector and tracker settings for all four recording conditions.
Detailed settings for the detector and tracker are provided in Appendix~\ref{app:detector_tracker_settings}.

In contrast, XGBoost, which is used for trajectory-level classification, requires hyperparameters such as tree depth and learning rate to be specified.
We use Optuna \cite{ref_optuna}, a hyperparameter optimization framework, to select hyperparameters based on classification performance on the validation set.
Table~\ref{tab:t08} lists the nine hyperparameters and their search ranges.

In each trial, we train the classifier on the training set using the specified hyperparameters and compute the log loss of its predictions on the validation set.
We conduct 100 trials and select the combination of hyperparameters that minimizes the log loss on the validation set.

Using the selected hyperparameters, we then train the final classifier on the training set alone.
The validation set is used only for hyperparameter selection and is not included in the final training process.
The test set is used only for the final performance evaluation, not for hyperparameter selection or classifier training.

To ensure reproducibility, we set both the random seed of the Optuna sampler and the random\_state of XGBoost to 42.

\subsection{Evaluation Protocol}

\subsubsection{EVALUATION METRICS}

The proposed method aims to improve player tracking performance by removing non-player trajectories from the tracking results.
Therefore, we use Higher Order Tracking Accuracy (HOTA)~\cite{ref_hota} as the primary evaluation metric because it accounts for both detection accuracy and association accuracy across frames.

Although removing non-player trajectories is expected to improve detection precision, incorrectly removing player trajectories results in missed detections.
Therefore, we also evaluate Detection Recall (DetRe) and Detection Precision (DetPr).

We use TrackEval~\cite{ref_trackeval} to compute these metrics.
To evaluate performance across multiple video sequences, we use the COMBINED results, which aggregate detection and association statistics rather than simply averaging the metric values of individual sequences.
For TeamTrack, we compute the COMBINED results on the official test set.
For TrackID3x3, following the four-fold evaluation described in Section IV-A, we take the arithmetic mean of the COMBINED results across the four folds for each recording condition.
To evaluate overall performance across the four recording conditions, we average the results of the four conditions with equal weight.

For trajectory-level classification, we also compute Precision, Recall, and F1-score using the ground-truth labels generated in Section IV-B.

\subsubsection{COMPARISON METHODS}

To evaluate the effect of non-player trajectory removal on tracking performance, we compare the tracking results with and without trajectory filtering using the proposed method.
We also directly use the ground-truth labels generated in Section IV-B to remove non-player trajectories and evaluate the resulting tracking performance as an oracle reference.
This oracle represents the tracking performance achieved when the classifier correctly classifies all trajectories according to the generated labels.
The details of each method are described below.

\noindent\textit{a) No Filtering}\par

No non-player trajectories are removed from the tracking results obtained by Deep-EIoU.
These results serve as the baseline for evaluating changes in tracking performance due to trajectory filtering.

\noindent\textit{b) Proposed Method}\par

Using the features described in Section III, XGBoost classifies each trajectory as a player or a non-player, and trajectories classified as non-players are removed.
The feature combinations used in the experiments are described in Section V.

\noindent\textit{c) GT-Derived Oracle}\par

We directly use the ground-truth labels generated in Section IV-B to remove trajectories labeled as non-players.
This allows us to evaluate tracking performance when all trajectories are classified according to the generated labels.

However, since the automatically generated labels are assigned at the trajectory level, they may not accurately distinguish players from non-players at each frame when a trajectory contains detections of both.
Therefore, the oracle results do not represent a strict upper bound on tracking performance.

\section{Experimental Results}

In this section, we compare tracking performance using individual feature groups and their combinations to evaluate the effectiveness of the proposed Group Features.
We also compare tracking performance with the baseline and the GT-Derived Oracle, evaluate tracking performance when transferring the classifier across different recording conditions, and assess the additional computational cost of the proposed method.
\subsection{Evaluation of Feature Configurations}
\label{sec:feature_evaluation}

\subsubsection{Effectiveness of the In-Area Observation Ratio}
\label{sec:area_feature_effectiveness}

The In-Area Observation Ratio represents the proportion of observed frames in which a trajectory is located within the estimated playing area.
For example, consider two trajectories observed in 800 and 20 frames, respectively, in a video sequence of 1,000 frames.
If both trajectories are located within the estimated playing area in all their observed frames, their In-Area Observation Ratio values are both 1.0.
In contrast, their Track Observation Ratio values are 0.8 and 0.02, respectively.

To also account for how long each trajectory is observed relative to the entire video sequence, we combine the Track Observation Ratio and the In-Area Observation Ratio.
Hereafter, we refer to this two-dimensional feature configuration as Observation Ratios.

To evaluate the effectiveness of the In-Area Observation Ratio when combined with other features, we also evaluate a feature configuration that adds the In-Area Observation Ratio to the 13-dimensional Individual Features.
Table~\ref{tab:area_feature_effect} shows the HOTA for each recording condition and the mean HOTA, DetRe, and DetPr across the four recording conditions for each feature configuration.

\begin{table*}[!t]
\caption{Within-condition tracking performance using individual, group, and combined features}
\label{tab:area_feature_effect}
\centering
\normalsize
\renewcommand{\arraystretch}{1.2}
\setlength{\tabcolsep}{4pt}
\begin{adjustbox}{max width=\textwidth}
\begin{tabular}{lllcccccccc}
\hline
 & & & & \multicolumn{4}{c}{HOTA by condition}
 & \multicolumn{3}{c}{Mean performance} \\
\cline{5-8}\cline{9-11}
Category & Feature ID & Feature configuration & Dim.
 & TT-I & TT-O & T3-D & T3-O & HOTA & DetRe & DetPr \\
\hline
Individual
 & A & Track Observation Ratio & 1
 & 37.25 & 49.21 & 61.56 & 38.37
 & 46.60 & 71.63 & 58.10 \\
 & B & Detection Confidence & 3
 & \underline{46.12} & \underline{\textbf{56.03}} & \underline{64.05} & 46.70
 & \underline{53.23} & \underline{78.42} & 73.67 \\
 & C & 30-Frame Displacement & 3
 & 45.01 & 52.87 & 62.51 & \underline{51.29}
 & 52.92 & 75.73 & 75.77 \\
 & D & Frame-to-Frame Displacement & 6
 & 44.67 & 52.50 & 62.81 & 51.18
 & 52.79 & 74.81 & \underline{76.36} \\
\hline
Group
 & E & In-Area Observation Ratio & 1
 & \underline{48.60} & \underline{52.03} & \underline{65.12} & 50.34
 & \underline{54.02} & \underline{75.54} & \underline{79.34} \\
 & F & Relative Motion Statistics (RM-Stats) & 4
 & 45.63 & 47.38 & 64.62 & 50.84
 & 52.12 & 70.95 & 76.63 \\
 & G & Relative Motion Histogram (RM-Hist) & 64
 & 48.07 & 50.11 & 64.22 & \underline{\textbf{51.37}}
 & 53.44 & 75.14 & 78.62 \\
\hline
Combined
 & A B C D & Individual Features & 13
 & 46.25 & 54.65 & 64.28 & 51.21
 & 54.10 & 78.79 & 77.21 \\
 & A E & Observation Ratios & 2
 & 48.63 & \underline{55.61} & 65.18 & 50.07
 & 54.87 & \underline{\textbf{78.96}} & 79.08 \\
 & A B C D E & Individual Features + In-Area & 14
 & \underline{\textbf{49.45}} & 54.66 & \underline{\textbf{65.21}} & \underline{51.24}
 & \underline{\textbf{55.14}} & 78.44 & \underline{\textbf{80.62}} \\
\hline
\end{tabular}
\end{adjustbox}

\smallskip
{\footnotesize
TT-I: TeamTrack Indoor; TT-O: TeamTrack Outdoor;
T3-D: TrackID3x3 Drone; T3-O: TrackID3x3 Outdoor.
An ID range includes all features in that range.
\underline{Underlining} indicates the best value within each category,
and \textbf{boldface} indicates the best value overall in each metric column.
\par}
\end{table*}

As shown in Table~\ref{tab:area_feature_effect}, among the seven feature groups evaluated individually, the In-Area Observation Ratio achieved the highest mean HOTA and mean DetPr.
In particular, despite being a one-dimensional feature, it achieved a mean HOTA of 54.02, which was close to the value of 54.10 achieved using the 13-dimensional Individual Features.

Combining the In-Area Observation Ratio with the Track Observation Ratio (Observation Ratios) improved the mean HOTA from 54.02 to 54.87.
With only two features, Observation Ratios outperformed the Individual Features in three of the four recording conditions.
Adding the In-Area Observation Ratio to the Individual Features also improved HOTA in all four recording conditions, resulting in a mean HOTA of 55.14.

These results demonstrate that the In-Area Observation Ratio is effective both when used alone and when combined with other features.

\subsubsection{Effectiveness of  Motion-based Features}
\label{sec:motion_feature_effect}

The Observation Ratios configuration captures how often a trajectory is observed across the entire video and how often its observed foot positions fall within the estimated playing area.
However, in sports videos, players move collectively in response to transitions between offense and defense and the progression of the game.
Therefore, players and non-players may differ in how their movement directions and magnitudes relate to those of the group of players.

To investigate whether incorporating such motion patterns in sports can further improve tracking performance, we add Relative Motion Statistics (RM-Stats) and Relative Motion Histogram (RM-Hist) to Observation Ratios.
We evaluate three feature configurations: Observation Ratios + RM-Stats (6 dimensions), Observation Ratios + RM-Hist (66 dimensions), and Observation Ratios + RM-Stats + RM-Hist (70 dimensions).
Table~\ref{tab:tracking_performance} shows the tracking performance of each feature configuration.

\begin{table*}[!t]
\caption{Within-condition tracking performance of non-player track removal}
\label{tab:tracking_performance}
\centering
\normalsize
\renewcommand{\arraystretch}{1.2}
\setlength{\tabcolsep}{4pt}
\begin{adjustbox}{max width=\textwidth}
\begin{tabular}{lcccccccc}
\hline
 & & \multicolumn{4}{c}{HOTA by condition}
 & \multicolumn{3}{c}{Mean performance} \\
\cline{3-6}\cline{7-9}
Method & Dim.
 & TT-I & TT-O & T3-D & T3-O & HOTA & DetRe & DetPr \\
\hline
No Filtering (Baseline) & --
 & 36.20 & 44.90 & 59.61 & 36.92
 & 44.41 & \textbf{81.54} & 50.02 \\
\hline
Observation Ratios & 2
 & 48.63 & \textbf{55.61} & \textbf{65.18} & 50.07
 & 54.87 & 78.96 & 79.08 \\
Observation Ratios + RM-Stats & 6
 & 49.45 & 54.13 & 65.16 & 51.00
 & 54.94 & 77.48 & 80.07 \\
Observation Ratios + RM-Hist & 66
 & 48.64 & 54.98 & \textbf{65.18} & \textbf{51.31}
 & \textbf{55.03} & 77.62 & \textbf{80.34} \\
Observation Ratios + RM-Stats + RM-Hist & 70
 & \textbf{49.50} & 54.09 & \textbf{65.18} & 51.24
 & 55.00 & 77.84 & 80.24 \\
\hline
GT-Derived Oracle & --
 & 49.25 & 56.10 & 65.20 & 51.39
 & 55.49 & 80.41 & 80.33 \\
\hline
\end{tabular}
\end{adjustbox}

\par\smallskip
{\footnotesize
TT-I: TeamTrack Indoor;
TT-O: TeamTrack Outdoor;
T3-D: TrackID3x3 Drone;
T3-O: TrackID3x3 Outdoor.\\
\textbf{Boldface} indicates the best value in each metric column, excluding the GT-Derived Oracle.
\par}
\end{table*}

All three feature configurations that include Motion-based Features achieved higher mean HOTA than Observation Ratios, but the improvements ranged from only 0.07 to 0.16 points.
For individual recording conditions, Observation Ratios + RM-Stats + RM-Hist on TeamTrack Indoor and Observation Ratios + RM-Hist on TrackID3x3 Outdoor outperformed Observation Ratios by 0.87 and 1.24 points, respectively.
In contrast, on TeamTrack Outdoor, all configurations that include Motion-based Features showed lower HOTA than Observation Ratios.

These results indicate that the effect of adding Motion-based Features varies across recording conditions, and that the improvement in mean HOTA is limited when training and testing under the same recording condition.
The effectiveness of Motion-based Features when transferring the classifier across different recording conditions is examined in Section~\ref{sec:cross_condition_transfer}.

\subsection{Tracking Performance}
\label{sec:tracking_performance}

To evaluate the effectiveness of non-player trajectory removal, we compare the tracking performance of the proposed method with that of No Filtering and the GT-Derived Oracle shown in Table~\ref{tab:tracking_performance}.

All four feature configurations of the proposed method achieved higher HOTA than No Filtering under all four recording conditions.
In particular, even with the two-dimensional feature configuration Observation Ratios, the mean HOTA improved by 10.46 points, from 44.41 to 54.87.

With Observation Ratios, the mean DetRe decreased by 2.58 points, from 81.54 to 78.96, while the mean DetPr increased by 29.06 points, from 50.02 to 79.08.
These results indicate that the proposed method removes non-player trajectories while limiting the loss of player detections.

The GT-Derived Oracle achieved a mean HOTA of 55.49, and the differences between this value and those of the four feature configurations ranged from 0.46 to 0.62 points.
Thus, the proposed method achieved tracking performance close to that obtained by directly filtering trajectories using labels derived from the ground-truth annotations.

\begin{figure*}[!t]
\centering
\includegraphics[width=\textwidth,height=.42\textheight,keepaspectratio]{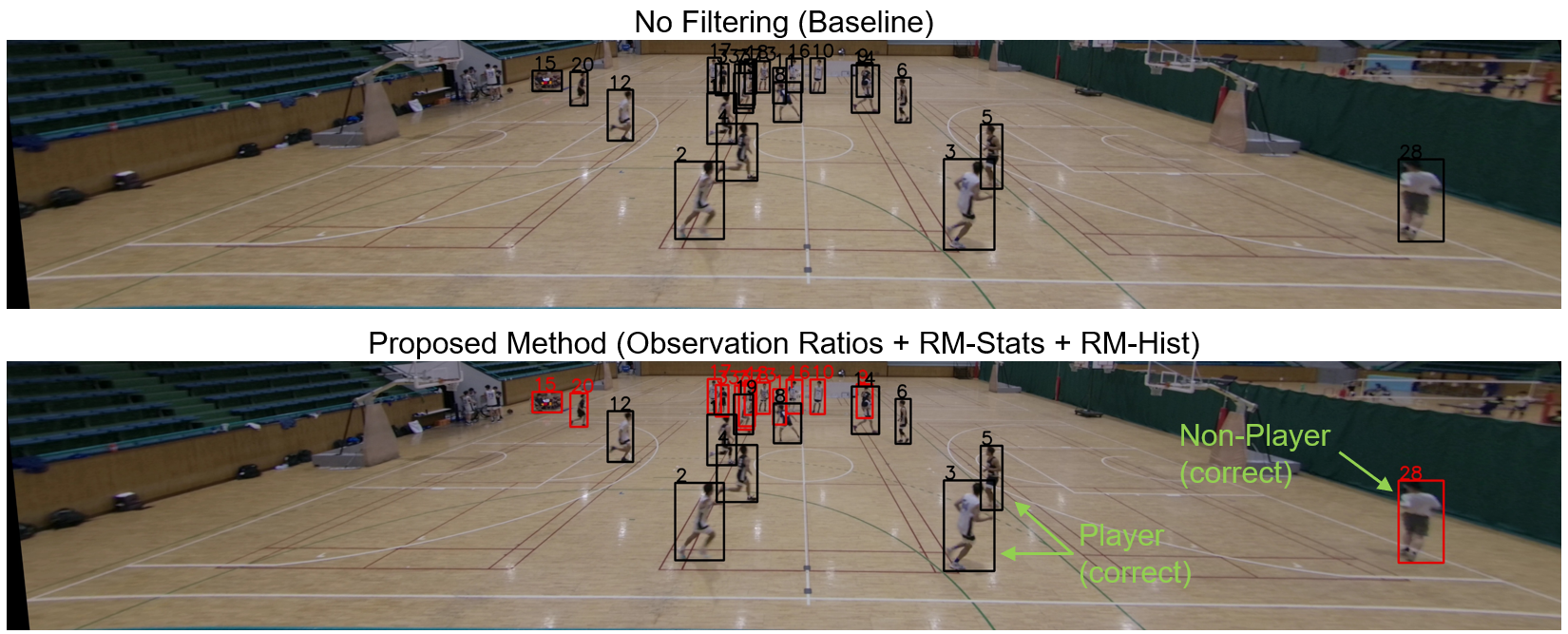}
\caption{Player/non-player track classification using Observation Ratios + RM-Stats + RM-Hist.
 Top: Baseline tracking results using YOLOX and Deep-EIoU.
 Bottom: Classification results before removal. Red boxes indicate tracks selected for removal, and black boxes indicate retained tracks.
}
 \label{fig:tracking_comparison}
\end{figure*}

Fig.~\ref{fig:tracking_comparison} shows the tracking results of Deep-EIoU (No Filtering) and those after non-player trajectory removal using the proposed method.
The red bounding boxes indicate detections classified as non-players by the proposed method.
While No Filtering includes many non-player detections, the proposed method removes non-player trajectories while retaining player trajectories, as illustrated in the figure.

\subsection{Cross-Condition Transfer}
\label{sec:cross_condition_transfer}

As discussed in Section I, fine-tuning a detector for a specific recording environment may reduce its detection performance in other environments.
In addition, fine-tuning the detector for each recording environment increases the cost of preparing training data and training the model.
Similarly, if we need to retrain the trajectory classifier for each recording environment, the proposed method becomes less practical.

Therefore, we evaluate tracking performance when a trajectory classifier trained under one recording condition is applied to another without retraining.
We evaluate transfer in both directions between Indoor and Outdoor for TeamTrack and between Drone and Outdoor for TrackID3x3.

For comparison, we use No Filtering and the feature configuration using only Individual Features.
Table~\ref{tab:cross_condition_transfer} shows the tracking performance for each transfer direction.
For example, TT-O $\rightarrow$ TT-I indicates that XGBoost is trained on TeamTrack Outdoor and evaluated on TeamTrack Indoor.

For TeamTrack, we use the training and validation sets of the source condition to build the classifier and apply it to the test set of the target condition.
For TrackID3x3, we build four classifiers using different training and validation group assignments in the source condition and apply each classifier to all video sequences in the target condition.
We compute the COMBINED HOTA for each evaluation and report the mean HOTA across the four evaluations for TrackID3x3.
Unlike the within-condition evaluation, the cross-condition transfer evaluation for TrackID3x3 computes the COMBINED HOTA over all target sequences rather than separately for each test fold.
Therefore, the HOTA values of No Filtering and the GT-Derived Oracle differ between the two evaluation protocols.

\begin{table*}[!t]
\caption{Tracking performance under cross-condition transfer}
\label{tab:cross_condition_transfer}
\centering
\normalsize
\renewcommand{\arraystretch}{1.2}
\setlength{\tabcolsep}{4pt}
\begin{adjustbox}{max width=\textwidth}
\begin{tabular}{llccccc}
\hline
Method & Feature ID
& TT-O \(\to\) TT-I
& TT-I \(\to\) TT-O
& T3-O \(\to\) T3-D
& T3-D \(\to\) T3-O
& Mean \\
\hline
No Filtering (Baseline) & --
& 36.20 & 44.90 & 64.88 & 36.94 & 45.73 \\
Individual Features & A B C D
& 45.51 & 12.30 & 64.74 & \textbf{50.51} & 43.27 \\
\hline
Observation Ratios & A E
& 48.88 & \textbf{56.04} & 68.79 & 48.86 & 55.64 \\
Observation Ratios + RM-Stats & A E F
& 48.82 & 53.56 & 68.78 & 49.98 & 55.29 \\
Observation Ratios + RM-Hist & A E G
& \textbf{49.18} & 54.12 & \textbf{69.69} & 50.01 & \textbf{55.75} \\
Observation Ratios + RM-Stats + RM-Hist & A E F G
& 46.56 & 54.15 & 69.38 & 50.04 & 55.03 \\
\hline
GT-Derived Oracle & --
& 49.25 & 56.10 & 69.84 & 51.44 & 56.66 \\
\hline
\end{tabular}
\end{adjustbox}

\par\smallskip
{\footnotesize
Feature IDs follow Table~\ref{tab:area_feature_effect}.
The arrow indicates the direction from the source condition to the target condition.
All values represent HOTA.
Mean denotes the equally weighted average across the four transfer directions.
GT-Derived Oracle removes tracks labeled as non-players based on their overlap with ground-truth player boxes.
\textbf{Boldface} indicates the best value in each metric column, excluding the GT-Derived Oracle.
\par}
\end{table*}

As shown in Table~\ref{tab:cross_condition_transfer}, all four feature configurations of the proposed method outperformed No Filtering in all four transfer directions.
In particular, even with the two-dimensional feature configuration Observation Ratios, the mean HOTA across the four transfer directions improved from 45.73 to 55.64.

In contrast, when using the 13-dimensional Individual Features, the HOTA for transfer from TeamTrack Indoor to Outdoor dropped to 12.30, well below that of No Filtering.
Observation Ratios achieved a HOTA of 56.04 in the same transfer direction.
Furthermore, Observation Ratios outperformed the Individual Features in three of the four transfer directions and improved the mean HOTA from 43.27 to 55.64.

These results demonstrate that the proposed method can improve tracking performance under different recording conditions without retraining the trajectory classifier for each recording environment.

Regarding the effect of adding Motion-based Features, Observation Ratios + RM-Hist outperformed Observation Ratios in three of the four transfer directions.
In particular, HOTA improved by 0.90 points for Outdoor-to-Drone transfer and by 1.15 points for Drone-to-Outdoor transfer in TrackID3x3.
However, for transfer from TeamTrack Indoor to Outdoor, HOTA decreased for all configurations that include Motion-based Features.

When transferring the classifier across different recording conditions, both mean tracking performance and its stability across different training and validation group assignments in the source condition are important.
Table~\ref{tab:transfer_variability} shows the mean and sample standard deviation of HOTA across the four transfer evaluations for TrackID3x3.

\begin{table}[!t]
\caption{HOTA variability in cross-condition transfer experiments on TrackID3x3}
\label{tab:transfer_variability}
\centering
\normalsize
\renewcommand{\arraystretch}{1.2}
\setlength{\tabcolsep}{4pt}
\begin{adjustbox}{max width=\columnwidth}
\begin{tabular}{lcc}
\hline
Method
& T3-O \(\to\) T3-D
& T3-D \(\to\) T3-O \\
\hline
Observation Ratios
& \(68.79 \pm 2.00\)
& \(48.86 \pm 1.18\) \\
Observation Ratios + RM-Stats
& \(68.78 \pm 1.84\)
& \(49.98 \pm 0.31\) \\
Observation Ratios + RM-Hist
& \(69.69 \pm 0.18\)
& \(50.01 \pm 0.24\) \\
Observation Ratios + RM-Stats + RM-Hist
& \(69.38 \pm 0.65\)
& \(50.04 \pm 0.21\) \\
\hline
\end{tabular}
\end{adjustbox}

\par\smallskip
{\footnotesize
Values show the mean and sample standard deviation of HOTA
across four evaluations using different training and validation sets
in the source condition and the same video sequences
in the target condition.\par}
\end{table}

For both transfer directions in TrackID3x3, all feature configurations that add RM-Stats, RM-Hist, or both showed lower sample standard deviations of HOTA than Observation Ratios.
In particular, Observation Ratios + RM-Hist reduced the sample standard deviation from 1.18 to 0.24 for transfer from Drone to Outdoor and from 2.00 to 0.18 for transfer from Outdoor to Drone.
The mean HOTA also improved in both transfer directions.

These results suggest that Motion-based Features are effective not only in improving tracking performance but also in reducing performance variability when transferring the classifier across different recording conditions.

\subsection{Computational Cost}
\label{sec:computational_cost}

To evaluate the additional computational cost of applying the proposed method to an existing multi-object tracking method, we measure the processing time required for feature extraction, inference using the trained classifier, and non-player trajectory removal.

We use the 70-dimensional feature configuration Observation Ratios + RM-Stats + RM-Hist for this evaluation.
The experiments are conducted on a desktop PC with an AMD Ryzen 5 8600G CPU and 64 GB of RAM, using XGBoost 1.6.2 without a GPU.
For each video sequence, we perform one warm-up run followed by five measurement runs.
The processing time of the detector and tracker, metric computation, and file I/O are excluded from the measurements.
Classifier training is performed offline in advance and is also excluded; on the largest training split (TrackID3x3 Outdoor, Fold~1), hyperparameter optimization with 100 trials and the final model fitting took approximately 2.4 minutes, excluding feature extraction.
The runtime is measured on the official test split for TeamTrack and on all sequences (the union of the four test folds) for TrackID3x3.

Table~\ref{tab:postprocessing_runtime} shows the total video duration, number of trajectories, additional processing time, and additional processing time per minute of video for each recording condition.
The processing times for each recording condition and for all conditions combined are calculated independently as the medians of the total processing times across five runs.

For all 49 video sequences (115.9 minutes of video and 8,938 trajectories), the median additional processing time over the five runs was 57.1 seconds, corresponding to approximately 0.49 seconds per minute of video.
Feature extraction accounted for approximately 98.0\% of the additional processing time, while XGBoost inference for all 8,938 trajectories took approximately 0.13 seconds.
These results demonstrate that the proposed method can remove non-player trajectories from existing tracking results with low additional computational cost without using a GPU.

However, the proposed method is an offline post-processing approach that uses trajectory information from the entire video sequence.
Therefore, this evaluation does not demonstrate real-time performance in an online tracking setting.

\begin{table*}[!b]
\caption{Post-processing runtime of Observation Ratios + RM-Stats + RM-Hist}
\label{tab:postprocessing_runtime}
\centering
\normalsize
\renewcommand{\arraystretch}{1.0}
\setlength{\tabcolsep}{4pt}
\begin{adjustbox}{max width=\textwidth}
\begin{tabular}{lcccc}
\hline
Condition & Total video length [min] & Tracks
& Total processing time [s] & Processing time [s/min] \\
\hline
TeamTrack Indoor & 0.60 & 109 & 1.66 & 2.76 \\
TeamTrack Outdoor & 3.03 & 505 & 4.43 & 1.46 \\
TrackID3x3 Drone & 32.64 & 2,685 & 25.36 & 0.78 \\
TrackID3x3 Outdoor & 79.65 & 5,639 & 25.31 & 0.32 \\
\hline
Overall & 115.9 & 8,938 & 57.1 & 0.49 \\
\hline
\end{tabular}
\end{adjustbox}
\end{table*}

\begin{table*}[!b]
\caption{Track-level classification performance of Observation Ratios + RM-Stats + RM-Hist}
\label{tab:track_classification}
\centering
\small
\renewcommand{\arraystretch}{1.0}
\setlength{\tabcolsep}{4pt}
\begin{adjustbox}{max width=\textwidth}
\begin{tabular}{lccccccc}
\hline
 & \multicolumn{2}{c}{Track counts}
 & \multicolumn{3}{c}{Player class}
 & Non-player class & \\
\cline{2-3}\cline{4-6}\cline{7-7}
Condition & Total tracks & Player tracks
& Precision & Recall & F1-score
& F1-score & Macro-F1 \\
\hline
TeamTrack Indoor
& 109 & 55
& 0.955 & 0.764 & 0.848 & 0.874 & 0.861 \\
TeamTrack Outdoor
& 505 & 194
& 0.893 & 0.778 & 0.832 & 0.906 & 0.869 \\
TrackID3x3 Drone
& 2,685 & 913
& 0.914 & 0.921 & 0.918 & 0.957 & 0.937 \\
TrackID3x3 Outdoor
& 5,639 & 1,689
& 0.824 & 0.940 & 0.878 & 0.943 & 0.910 \\
\hline
\end{tabular}
\end{adjustbox}
\end{table*}
\section{Conclusion}
\label{sec:conclusion}

In this study, we proposed a post-processing method for removing non-player trajectories in multi-object tracking of sports videos.
The proposed method constructs the Reference Group based on cumulative displacement and extracts two types of features: the In-Area Observation Ratio based on the playing area estimated from the Reference Group and Motion-based Features that describe motion relative to the reference group.
Using these features, we classify all trajectories as players or non-players and remove those classified as non-players.

In the evaluation under four recording conditions, combining only the Track Observation Ratio and the In-Area Observation Ratio into a two-dimensional feature vector improved the mean HOTA from 44.41 to 54.87.
In the cross-condition transfer evaluation, the proposed method also outperformed No Filtering in all transfer directions.
Furthermore, in both transfer directions of TrackID3x3, adding Motion-based Features reduced the variability in tracking performance across different training and validation group assignments in the source condition.

The proposed method requires neither manual specification of the court location nor homography-based coordinate transformation and can be applied without modifying existing detectors or trackers.
With Observation Ratios + RM-Stats + RM-Hist, the proposed method processed 8,938 trajectories obtained from 115.9 minutes of video in 57.1 seconds using only a CPU.
These results suggest that the proposed method can improve player tracking performance with low additional computational cost while reducing the need for model retraining for each recording environment.

Future work includes extending the evaluation to other sports and recording environments and extending the proposed method to online non-player trajectory removal by updating features incrementally.

\FloatBarrier
\appendices

\section{Track-Level Classification Performance}
\label{app:track_classification}

Table~\ref{tab:track_classification} shows the track-level classification performance using Observation Ratios + RM-Stats + RM-Hist.
Classification performance is evaluated using the ground-truth labels generated in Section IV-B.
Macro-F1 is the arithmetic mean of the F1-scores for the player and non-player classes.

These results represent classification performance at the track level and differ from tracking performance, which considers frame-level detections and associations across frames.

\begin{table*}[!b]
\caption{Complete tracking performance results across four recording conditions}
\label{tab:complete_tracking_performance}
\centering
\small
\renewcommand{\arraystretch}{1.0}
\setlength{\tabcolsep}{4pt}
\begin{adjustbox}{max width=\textwidth}
\begin{tabular}{lllcccccccc}
\hline
 & & & & \multicolumn{4}{c}{HOTA by condition}
 & \multicolumn{3}{c}{Mean performance} \\
\cline{5-8}\cline{9-11}
Category & Feature ID & Feature configuration & Dim.
& TT-I & TT-O & T3-D & T3-O
& HOTA & DetRe & DetPr \\
\hline
Oracle & -- & GT-Derived Oracle & --
& 49.25 & 56.10 & 65.20 & 51.39
& 55.49 & 80.41 & 80.33 \\
\hline
Baseline & -- & No Filtering (Baseline) & --
& 36.20 & 44.90 & 59.61 & 36.92
& 44.41 & 81.54 & 50.02 \\
\hline
Individual & A & Track Observation Ratio & 1
& 37.25 & 49.21 & 61.56 & 38.37
& 46.60 & 71.63 & 58.10 \\
 & B & Detection Confidence & 3
& 46.12 & 56.03 & 64.05 & 46.70
& 53.23 & 78.42 & 73.67 \\
 & C & 30-Frame Displacement & 3
& 45.01 & 52.87 & 62.51 & 51.29
& 52.92 & 75.73 & 75.77 \\
 & D & Frame-to-Frame Displacement & 6
& 44.67 & 52.50 & 62.81 & 51.18
& 52.79 & 74.81 & 76.36 \\
\hline
Group & E & In-Area Observation Ratio & 1
& 48.60 & 52.03 & 65.12 & 50.34
& 54.02 & 75.54 & 79.34 \\
 & F & Relative Motion Statistics & 4
& 45.63 & 47.38 & 64.62 & 50.84
& 52.12 & 70.95 & 76.63 \\
 & G & Relative Motion Histogram & 64
& 48.07 & 50.11 & 64.22 & 51.37
& 53.44 & 75.14 & 78.62 \\
\hline
Combined & A B C D & Individual Features & 13
& 46.25 & 54.65 & 64.28 & 51.21
& 54.10 & 78.79 & 77.21 \\
 & A B C D E & Individual Features + In-Area & 14
& 49.45 & 54.66 & 65.21 & 51.24
& 55.14 & 78.44 & 80.62 \\
 & A B C D E F & Individual Features + In-Area + RM-Stats & 18
& 49.46 & 54.53 & 65.20 & 51.25
& 55.11 & 78.13 & 80.63 \\
 & A B C D E F G & Individual Features + In-Area + RM-Stats + RM-Hist & 82
& 49.46 & 54.65 & 65.21 & 51.25
& 55.14 & 78.38 & 80.64 \\
 & E G & In-Area + RM-Hist & 65
& 48.61 & 51.86 & 65.13 & 50.98
& 54.15 & 76.23 & 79.90 \\
 & E F G & In-Area + RM-Stats + RM-Hist & 69
& 48.64 & 53.44 & 65.16 & 50.96
& 54.55 & 75.98 & 79.86 \\
 & A E & Observation Ratios & 2
& 48.63 & 55.61 & 65.18 & 50.07
& 54.87 & 78.96 & 79.08 \\
 & A E F & Observation Ratios + RM-Stats & 6
& 49.45 & 54.13 & 65.16 & 51.00
& 54.94 & 77.48 & 80.07 \\
 & A E G & Observation Ratios + RM-Hist & 66
& 48.64 & 54.98 & 65.18 & 51.31
& 55.03 & 77.62 & 80.34 \\
 & A E F G & Observation Ratios + RM-Stats + RM-Hist & 70
& 49.50 & 54.09 & 65.18 & 51.24
& 55.00 & 77.84 & 80.24 \\
\hline
\end{tabular}
\end{adjustbox}

\par\smallskip
{\footnotesize
Feature IDs follow Table~\ref{tab:area_feature_effect}.
TT-I: TeamTrack Indoor;
TT-O: TeamTrack Outdoor;
T3-D: TrackID3x3 Drone;
T3-O: TrackID3x3 Outdoor.\\
In-Area: In-Area Observation Ratio;
RM-Stats: Relative Motion Statistics;
RM-Hist: Relative Motion Histogram.\\
GT-Derived Oracle removes tracks labeled as non-players based on their overlap with ground-truth player boxes.
\par}
\end{table*}

\section{Detector and Tracker Settings}
\label{app:detector_tracker_settings}

For YOLOX, the input resolution is set to \(800 \times 1440\), the detection confidence threshold to 0.1, and the non-maximum suppression (NMS) threshold to 0.7.

The main settings of Deep-EIoU are as follows: \texttt{track\_high\_thresh} = 0.6, \texttt{track\_low\_thresh} = 0.1, \texttt{new\_track\_thresh} = 0.7, \texttt{track\_buffer} = 60, \texttt{match\_thresh} = 0.8, \texttt{aspect\_ratio\_thresh} = 1.6, \texttt{min\_box\_area} = 10, and \texttt{nms\_thres} = 0.7.
Re-ID is enabled using the \texttt{osnet\_x1\_0}\cite{ref_osnet}, with \texttt{proximity\_thresh} = 0.5 and \texttt{appearance\_thresh} = 0.25.

For YOLOX and the Re-ID model, we use the pretrained weights officially provided by Deep-EIoU \cite{ref_deepeiou_repo}.
Neither model is fine-tuned for the main tracking performance evaluation.
However, for the qualitative comparisons in Fig.~\ref{fig:domain_shift}(b) and Fig.~\ref{fig:domain_shift}(d), we use YOLOX fine-tuned on outdoor game videos.
The same detector and tracker settings are used for all four recording conditions.

\section{Complete Results of Feature Configurations}
\label{app:feature_configuration_results}

In addition to the feature configurations presented in Section V, we evaluated other combinations of features.
Table~\ref{tab:complete_tracking_performance} shows the HOTA for each recording condition and the mean HOTA, DetRe, and DetPr across the four recording conditions for all 17 feature configurations, No Filtering, and the GT-Derived Oracle.
Table~\ref{tab:complete_transfer_performance} also shows the HOTA for each of the four cross-condition transfer directions.

\begin{table*}[!b]
\caption{Complete tracking performance results under cross-condition transfer}
\label{tab:complete_transfer_performance}
\centering
\small
\renewcommand{\arraystretch}{1.0}
\setlength{\tabcolsep}{4pt}
\begin{adjustbox}{max width=\textwidth}
\begin{tabular}{lllcccc}
\hline
Category & Feature ID & Feature configuration
& TT-O \(\to\) TT-I
& TT-I \(\to\) TT-O
& T3-O \(\to\) T3-D
& T3-D \(\to\) T3-O \\
\hline
Oracle & -- & GT-Derived Oracle
& 49.25 & 56.10 & 69.84 & 51.44 \\
\hline
Baseline & -- & No Filtering (Baseline)
& 36.20 & 44.90 & 64.88 & 36.94 \\
\hline
Individual & A & Track Observation Ratio
& 37.59 & 49.05 & 43.83 & 38.15 \\
 & B & Detection Confidence
& 43.12 & 54.78 & 67.14 & 40.52 \\
 & C & 30-Frame Displacement
& 45.41 & 51.99 & 54.09 & 49.89 \\
 & D & Frame-to-Frame Displacement
& 16.79 & 6.27 & 50.10 & 50.42 \\
\hline
Group & E & In-Area Observation Ratio
& 41.30 & 55.03 & 66.56 & 49.98 \\
 & F & Relative Motion Statistics
& 38.58 & 53.77 & 68.70 & 50.33 \\
 & G & Relative Motion Histogram
& 43.36 & 53.09 & 68.81 & 51.13 \\
\hline
Combined & A B C D & Individual Features
& 45.51 & 12.30 & 64.74 & 50.51 \\
 & A B C D E & Individual Features + In-Area
& 49.46 & 12.03 & 68.14 & 50.17 \\
 & A B C D E F & Individual Features + In-Area + RM-Stats
& 47.41 & 47.11 & 67.72 & 50.14 \\
 & A B C D E F G & Individual Features + In-Area + RM-Stats + RM-Hist
& 47.41 & 33.16 & 67.81 & 50.14 \\
 & E G & In-Area + RM-Hist
& 41.66 & 54.06 & 68.50 & 50.12 \\
 & E F G & In-Area + RM-Stats + RM-Hist
& 47.06 & 51.55 & 67.70 & 50.14 \\
 & A E & Observation Ratios
& 48.88 & 56.04 & 68.79 & 48.86 \\
 & A E F & Observation Ratios + RM-Stats
& 48.82 & 53.56 & 68.78 & 49.98 \\
 & A E G & Observation Ratios + RM-Hist
& 49.18 & 54.12 & 69.69 & 50.01 \\
 & A E F G & Observation Ratios + RM-Stats + RM-Hist
& 46.56 & 54.15 & 69.38 & 50.04 \\
\hline
\end{tabular}
\end{adjustbox}

\par\smallskip
{\footnotesize
Feature IDs and abbreviations follow Tables~\ref{tab:area_feature_effect} and~\ref{tab:complete_tracking_performance}.
Arrows run from source to target.
All scores are HOTA.\\
TrackID3x3 scores are averaged across four source-side training/validation splits with fixed target sequences.
\par}
\end{table*}

\FloatBarrier
\section*{ACKNOWLEDGMENT}

\noindent\textbf{Funding.} This work was partially supported by the Research Institute for Science and Technology of Tokyo Denki University, Japan, under Grant Q25J-01.

\noindent\textbf{Image credits.} The basketball frames in Figs.~\ref{fig:domain_shift}, \ref{fig:estimated_playing_area}, and~\ref{fig:tracking_comparison} are from \href{https://www.kaggle.com/datasets/atomscott/teamtrack}{TeamTrack} by Scott et al.~\cite{ref_teamtrack} (\href{https://github.com/AtomScott/TeamTrack/blob/main/LICENSE}{MIT license}). The overlays show the results of the analyses in this study.

\noindent\textbf{Use of AI tools.} The authors were responsible for the conception of the study, the analysis, and the organization of the paper.
While drafting the manuscript in Japanese, their native language, the authors used ChatGPT (OpenAI) and Claude (Anthropic) to assist in refining the section structure and proofreading the Japanese text.
These tools were subsequently used to translate the entire manuscript into English and proofread the English text.
The authors also used these tools to generate and revise experimental code.
All AI-generated or AI-revised code and text, as well as the suggestions provided by these tools, were reviewed by the authors and revised as necessary.

\begingroup
\small
\raggedright

\bibliographystyle{IEEEtran}
\bibliography{Authors/bibtex}

\endgroup
\end{document}